\documentclass[a4paper,fleqn]{cas-dc}

\usepackage[authoryear]{natbib}
\usepackage{algorithm}
\usepackage[noend]{algpseudocode}

\newcommand{\Acoh}{A^{\mathrm{coh}}}
\newcommand{\Adis}{A^{\mathrm{dis}}}
\newcommand{\mAcoh}{\bar{A}^{\mathrm{coh}}}
\newcommand{\mAdis}{\bar{A}^{\mathrm{dis}}}

\newcolumntype{P}[1]{@{\extracolsep{\fill}}>{\raggedright\arraybackslash}p{#1}}
\newcolumntype{Q}[1]{@{\extracolsep{\fill}}>{\centering\arraybackslash}p{#1}}
\makeatletter
\def\@dbflt#1{\@ifnextchar[{\@xdblfloat{#1}}%
    {\edef\reserved@a{\noexpand\@xdblfloat{#1}[\csname
  fps@#1\endcsname]}\reserved@a}}
  \makeatother

\ExplSyntaxOn
\bool_gset_true:N \g_stm_nologo_bool
\ExplSyntaxOff

\makeatletter
\AddToHook{enddocument/afterlastpage}{\immediate\write\@auxout
  {\string\csxdef{lastpage}{\the\numexpr\value{page}-1\relax}}}
\makeatother

\begin{document}
  \let\WriteBookmarks\relax
  \def\floatpagepagefraction{1}
  \def\textpagefraction{.001}

  \shorttitle{Cross-cohort generalization of medical foundation models}
  \shortauthors{K. Mouheb et al.}

  \title[mode=title]{Assessing Cross-Cohort Generalization of Medical
  Foundation Models for MRI-based Alzheimer's Disease Classification}

  \author[1]{Kaouther Mouheb}[orcid=0000-0002-8991-9405,degree={}]
  \cormark[1]
  \ead{k.mouheb@erasmusmc.nl}

  \author[1,2]{Gennady V. Roshchupkin}
  \author[3]{Racha Badreddine}
  \author[1]{Myrthe F. van Haaften}
  \author[1]{Wenjie Kang}
  \author[1]{Stefan Klein}
  \author[1]{Esther E. Bron}[degree={for the Alzheimer's Disease
  Neuroimaging Initiative\textsuperscript{1}}]

  \affiliation[1]{organization={Department of Radiology and Nuclear
    Medicine, Erasmus MC},
    addressline={Dr.\ Molewaterplein 40},
    postcode={3015 GD},
    city={Rotterdam},
  country={The Netherlands}}

  \affiliation[2]{organization={Department of Epidemiology, Erasmus MC},
    addressline={Dr.\ Molewaterplein 40},
    postcode={3015 GD},
    city={Rotterdam},
  country={The Netherlands}}

  \affiliation[3]{organization={Department of Computer Engineering,
    Istanbul Technical University},
    addressline={Ayaza\u{g}a Campus, Maslak},
    postcode={34469},
    city={Istanbul},
  country={Turkey}}

  \cortext[1]{Corresponding author}
  \fntext[1]{Data used in preparation of this article were obtained in
    part from the Alzheimer's Disease Neuroimaging Initiative (ADNI)
    database (\url{adni.loni.usc.edu}). As such, the investigators within
    the ADNI contributed to the design and implementation of ADNI and/or
    provided data but did not participate in analysis or writing of this
    report. A complete listing of ADNI investigators can be found at:
  \url{http://adni.loni.usc.edu/wp-content/uploads/how_to_apply/ADNI_Acknowledgement_List.pdf}}

  \begin{abstract}
    Foundation models (FMs) are trained to learn generalizable features
    that can be adapted to downstream tasks with limited labeled data.
    However, their features may encode cohort-specific
    information that could bias downstream classifiers toward the cohort
    used for adaptation.
    We investigated whether the separability of the adaptation and
    target cohorts in the FM feature space is associated with
    cross-cohort performance in Alzheimer's disease (AD) classification.
    We used 3095 T1-weighted MRI scans from six dementia cohorts, and six
    medical FMs (SAM-Med3D, BrainIAC, 3DINO, Medical-SAM2, Curia-2
    and nnFoundation).
    Cohort separability was quantified as the area under the
    ROC curve (AUC) of a linear probe distinguishing the participants of
    two cohorts. Generalization was quantified as the AUC of a linear probe
    classifying AD versus cognitively normal (CN) participants, adapted on
    one cohort and tested on the others. A linear mixed-effects model was used
    to quantify the relationship between cohort separability and generalization.
    The cohorts were highly separable in the FM feature space (mean AUC 0.83), and AD classification
    AUC decreased by an average of 0.09 on unseen cohorts.
    Higher separability was associated with lower external AUC ($\beta=-0.21$,
    95\% CI $[-0.29,-0.13]$, $p<0.001$). This association held for all FMs,
    and remained significant after adjusting for
    demographic and acquisition differences ($\beta=-0.16$, $p=0.001$).
    We conclude that feature-level cohort separability could serve as an
    indicator of when an FM requires additional adaptation 
    before deployment in new clinical settings.
  \end{abstract}


  \maketitle

  \section{Introduction}\label{sec:intro}

  Artificial intelligence (AI) has been widely explored for diagnosing
  Alzheimer's disease (AD) \citep{rathore2017review,wen2020cnn}.
  Several studies have shown that AI techniques, particularly deep
  learning (DL), achieve high performance in AD diagnosis
  \citep{bron2022tenyears}. However, these models are typically trained
  on large-scale research datasets, which limits their applicability in
  real-world clinical settings \citep{leming2023challenges}. Datasets
  derived from routine clinical practice are much smaller and more
  heterogeneous, making it challenging to train high-performing DL
  models on them \citep{ghassemi2020review}. Developing methods that
  remain robust with limited, heterogeneous clinical data is therefore
  essential for clinical translation.

  Medical foundation models (FMs) have emerged as a promising approach
  to improve generalization. FMs are based on large, often
  transformer-based, architectures and trained on large-scale and
  diverse datasets \citep{moor2023foundation}. For example,
  \citet{tak2026brainiac} proposed BrainIAC, an FM specialized for
  brain MRI analysis that showed promising downstream performance on
  multiple tasks.
  Because of their large architectures and training data,
  FMs have the potential to learn generalizable, high-quality
  representations that can be adapted for downstream tasks with limited
  annotated data at reduced computational cost
  \citep{moor2023foundation}. In the field of dementia,
  \citet{xue2024dementia} employed an FM to extract features from brain
  MRIs, which were combined with clinical variables for dementia
  diagnosis. Their approach achieved high diagnostic performance
  without fine-tuning the FM. Together,
  these studies demonstrate that FMs can learn transferable
  representations from large-scale data, motivating further
  investigation of how well these representations generalize across
  diverse clinical settings.

  Despite their promise, FMs fail to generalize in some cases, where
  specialized models remain superior in performance
  \citep{ambsdorf2025general}. In segmentation tasks, studies have
  shown that the similarity between the FM's training dataset and the
  test dataset influences performance, where FMs tend to
  perform better when the data distributions are closely aligned
  \citep{dong2025mricore}. For classification tasks, FMs are typically
  applied by training a classifier on features extracted from a labeled
  dataset using the frozen FM. However, recent findings indicate that
  these features may encode cohort-specific information such as
  demographic features and image acquisition parameters, potentially
  biasing predictions toward the cohorts used for adaptation
  \citep{lin2025institution}. The impact of such cohort encoding on the
  cross-cohort generalization of adapted FMs remains underexplored.
  Moreover, AD classification methods are mostly developed and validated
  on a few large research cohorts \citep{bron2022tenyears}, whose
  participants, recruitment and scanners differ from those of the clinical
  settings and populations in which FM-based models would be deployed.

  We hypothesize that FM generalization decreases as feature-level
  separability between the adaptation and test cohorts increases. We
  evaluate this hypothesis using six dementia cohorts and six FMs by
  analyzing the relationship between cohort separability and downstream
  AD classification performance. Our contributions can be summarized as follows:
  \begin{enumerate}[(i)]
    \item We benchmark six publicly available medical FMs on six
      dementia cohorts that range from research cohorts to a
      memory-clinic cohort and two cohorts from populations that are
      underrepresented in neuroimaging research, from Latin America and
      Nigeria, with a common linear-probing protocol.
    \item We quantify feature-level cohort separability as the
      performance of a cohort classifier trained on the FM-derived
      features, and test its association with cross-cohort AD
      classification performance with a linear
      mixed-effects model.
    \item We examine whether this association is explained by
      demographic and acquisition differences between the cohorts,
      and whether feature harmonization with ComBat improves cross-cohort
      generalization.
  \end{enumerate}

  \section{Related work}\label{sec:related}

  \subsection{AI methods for AD classification}\label{sec:related:ad}

  The development of AI methods for AD classification has been driven by
  large research cohorts that make MRI available together with clinical
  and diagnostic data, such as the Alzheimer's Disease
  Neuroimaging Initiative (ADNI) \citep{mueller2005adni} and the Open Access
  Series of Imaging Studies (OASIS) \citep{lamontagne2019oasis3}. ADNI alone
  is used to develop or validate the
  methods of 60--90\% of published studies \citep{bron2022tenyears}.
  Early methods extracted hand-crafted features from structural MRI
  and classified
  them with conventional machine learning models such as support
  vector machines \citep{cuingnet2011ten}.
  DL methods, mostly convolutional neural networks (CNNs), learn the
  features directly from the images. Reported accuracies of AD detection
  in public datasets range from 58\% to 100\%, but many studies did not
  address data leakage or cross-dataset generalization
  \citep{leming2023challenges}. 
  \citet{wen2020cnn} reported that CNNs trained on ADNI generalized well to 
  AIBL but lost more than 0.15 in balanced accuracy on OASIS, which they
  attributed to its less rigorous diagnostic criteria.
  \citet{bron2021crosscohort} found that the AUC of a support vector
  machine and a CNN trained on ADNI decreased slightly when they were
  applied to an external memory-clinic cohort.
  Because ADNI dominates the field,
  state-of-the-art performance on ADNI is likely to overestimate
  performance in clinical practice \citep{bron2022tenyears}. 
  Sex and age are also well-known confounders in MRI-based 
  AD classification \citep{klingenberg2023sex,leming2023challenges}.

  \subsection{Domain shift in medical
  imaging}\label{sec:related:da}

  A model applied to data from another cohort, scanner or hospital faces
  domain shift: the joint distribution of images and labels differs
  between the source domain (on which the model was trained) and the target
  domain (on which it is applied). 
  Following \citet{bendavid2010theory}, the target-domain error of a
  classifier can be bounded by its source-domain error, a divergence
  term measuring differences between the source and target input
  distributions, and a term accounting for how well a single
  classifier can perform on both domains.
  The divergence term can be estimated from
  unlabeled samples by training a classifier to distinguish source
  from target samples, with better discrimination indicating greater divergence.
  Such domain classifiers have been used to detect domain shift
  \citep{rabanser2019failing} and to predict the performance drop of a 
  model on unlabeled target domains \citep{elsahar2019annotate}.
  However, \citet{zhao2019invariant} showed that differences in
  class-conditional feature distributions can undermine target
  performance, and that aligning feature distributions when label
  distributions differ (e.g., due to different diagnostic criteria or disease 
  prevalence) can lead to low performance on both domains. 

  In medical imaging, domains typically correspond to cohorts or scanners.
  For biparametric MRI-based classification of prostate cancer
  aggressiveness, \citet{dealmeida2025impact} found that models performed
  better on data acquired with scanners from the same manufacturer
  as those used for training. 
  Models may rely on such non-biological features
  for prediction, a phenomenon known as shortcut learning.
  \citet{tinauer2025skull} showed that a CNN classifying AD relied mainly
  on the brain contour introduced by skull-stripping rather than on
  gray and white matter texture.
  To identify information encoded by a model, \citet{glocker2023split}
  used the Supervised Prediction Layer Information Test (SPLIT), which
  trains a new prediction layer on frozen model features to predict an
  attribute of interest. Applied to chest X-ray disease detection models,
  SPLIT revealed that their features encoded race and biological sex.
  However, the fact that a model encodes information does not establish
  that it uses it for prediction.
  Harmonization methods such as ComBat \citep{johnson2007combat} that
  remove additive and multiplicative site effects from image-derived
  measures are widely used in multi-site neuroimaging 
  \citep{fortin2018thickness}.

  \subsection{Medical imaging foundation models}\label{sec:related:fms}

  FMs are models trained on broad data, generally with self-supervision
  at scale, that can be adapted to a wide range of downstream tasks
  \citep{bommasani2021opportunities}.
  \citet{paschali2025foundation} characterize FMs in radiology by four
  properties: large-scale architectures and training data, knowledge
  extracted from multiple data modalities, self-supervised training that
  reduces the need for expert labels, and emergent capabilities beyond
  the training objectives.
  A pretrained FM is adapted to a task by zero-
  or few-shot inference, by linear probing, in which only a linear
  classifier is trained on
  top of the frozen encoder, or by fine-tuning the encoder,
  fully or with parameter-efficient methods
  \citep{paschali2025foundation,hu2022lora}.

  Medical FMs have been developed for multiple domains such as
  retinal imaging \citep{zhou2023retfound} and computational pathology
  \citep{chen2024uni}. In radiology, SAM-Med3D \citep{wang2025sammed3d}
  and Medical-SAM2 \citep{zhu2024medicalsam2} adapt SAM and SAM~2
  \citep{ravi2025sam2} for promptable 3D medical image segmentation, 
  whereas other FMs learn general-purpose representations by self-supervision
  on large collections of scans. Curia-2, for instance, was trained on
  a dataset of routine CT and MRI examinations acquired at a hospital 
  from 2019 to 2022, with 164 million CT and 64 million MR images
  \citep{saporta2026curia2}. Similarly, nnFoundation provides convolutional and 
  transformer-based 3D FMs pretrained on 2.1 million CT, MRI and PET volumes 
  from 125 datasets \citep{harsy2026nnfoundation}. 
  FMs can also be domain-specific; for example,
  BrainSegFounder \citep{cox2024brainsegfounder} and 
  BrainIAC \citep{tak2026brainiac} are FMs specialized for neuroimaging.

  Reviews of medical FMs also stress the risks of this paradigm. A
  failure mode of an FM is propagated to all downstream applications that
  are built on it \citep{moor2023foundation}, and high performance across
  many tasks does not guarantee high performance on novel tasks and clinical settings
  \citep{paschali2025foundation}. FMs can acquire societal biases from
  their training data, so they must be validated on
  large, representative populations with subgroup analyses before
  clinical deployment \citep{paschali2025foundation}. 

  \subsection{Generalization of foundation models}\label{sec:related:gfms}

  Several studies have examined when FM representations transfer to a
  downstream domain. 
  In computational
  pathology, the features of three FMs predicted the institution that
  contributed an image, and downstream models built on them degraded in
  out-of-distribution settings \citep{lin2025institution}.
  In mammography,
  \citet{germani2026mammography} found that the features of
  mammography-specific FMs encode dataset identity and lead to shortcut-like
  behavior, with bias mitigation techniques reducing disparities at the cost 
  of reduced aggregate performance. 
  For brain MRI, \citet{navarrogonzalez2026travelling} measured the
  cross-scanner reliability of the embeddings of five FMs in a
  travelling-heads dataset of 20 participants scanned on eight scanners
  from three vendors. The embeddings of models whose contrastive
  pretraining incorporated biological information, such as morphometrics
  or age, had good to excellent reliability, whereas those of purely
  self-supervised models had poor reliability, with 23--58\% of
  their variance attributable to the scanner. Whether such scanner
  dependence degrades downstream multi-site tasks was left as an open
  question.
  \citet{mouheb2026african} compared four FMs for the tasks of
  dementia classification in the Nigerian Brain cohort and
  brain tumor segmentation in BraTS-Africa; the performance differences
  between African and non-African cohorts were inconsistent and appeared
  more related to dataset size than to data origin.

  In summary, FM-derived features encode cohort-specific information,
  which can limit the cross-cohort generalization of FM-based classifiers.
  Transfer performance has been shown to depend on the pretraining data and objective. 
  However, the impact of feature-level cohort separability between the 
  adaptation and target cohorts on the downstream performance remains 
  underexplored, particularly for brain MRI.
  We investigate this question in the context of AD
  classification using six FMs and six public dementia cohorts.

  \section{Materials}\label{sec:materials}

  \begin{table*}[width=\textwidth,cols=6,pos=t]
    \caption{Demographic characteristics per cohort. Education is given
      in years of education (y) or in the categories recorded by the
    cohort.}\label{tab:demographics}
    \begin{tabular*}{\tblwidth}{@{}P{60pt}Q{26pt}Q{66pt}Q{50pt}Q{46pt}P{210pt}@{}}
      \toprule
      Cohort & N & \makecell{Age\\ (mean $\pm$ SD)} &
      \makecell{Sex\\ (female, \%)} & \makecell{Label\\ (AD, \%)} &
      \multicolumn{1}{c}{\makecell{Education level\\ (\%)}} \\
      \midrule
      ADNI & 931 & 74.0 $\pm$ 7.0 & 48.7 & 43.1 & $\le$12\,y: 15.6;
      13--16\,y: 45.2; $>$16\,y: 39.2 \\
      OASIS-3 & 1095 & 70.4 $\pm$ 8.9 & 55.8 & 21.8 & $\le$12\,y: 17.7;
      13--16\,y: 43.8; $>$16\,y: 38.4 \\
      OASIS-4 & 301 & 74.5 $\pm$ 8.8 & 53.8 & 84.4 & Grade school: 6.3;
      High school: 33.6; College: 22.9; Postgraduate: 27.6; Unknown: 9.6 \\
      AIBL & 355 & 74.0 $\pm$ 6.5$^{a}$ & 54.9 & 14.9 & Unknown: 100.0 \\
      BrainLAT & 363 & 71.6 $\pm$ 8.4$^{b}$ & 60.1 & 56.5 & $\le$12\,y:
      47.9; 13--16\,y: 31.1; $>$16\,y: 20.9 \\
      Nigerian Brain & 50 & 48.8 $\pm$ 19.9$^{c}$ & 44.0 & 46.0 & Secondary:
      46.0; Tertiary: 32.0; Informal: 22.0 \\
      \bottomrule
    \end{tabular*}
    \vspace{2pt}
    {\footnotesize\raggedright $^{a}$Age information was missing for 92
      participants. $^{b}$Age information was missing for 20 participants.
      $^{c}$The CN participants were considerably younger than the AD
    participants (CN: $34.7\pm12.6$, $n=27$; AD: $65.4\pm12.7$, $n=23$).\par}
  \end{table*}
  \subsection{Datasets}\label{sec:cohorts}

  We used a retrospective dataset of 3095 T1-weighted brain MRI scans
  from six dementia cohorts: ADNI \citep{mueller2005adni}, OASIS (including the OASIS-3 \citep{lamontagne2019oasis3}
  and OASIS-4 \citep{koenig2020oasis4} cohorts), the Australian Imaging,
  Biomarkers and Lifestyle study of ageing (AIBL)
  \citep{ellis2009aibl}, the Latin American Brain Health Institute
  dataset (BrainLAT) \citep{prado2023brainlat}, and a clinical cohort
  from Nigeria (Nigerian Brain) \citep{wogu2025nigerian}. The cohorts
  were selected to cover a range of settings: 
  ADNI, OASIS-3 and AIBL are research cohorts from North America
  and Australia, OASIS-4 is a memory-clinic cohort, BrainLAT
  was acquired at multiple Latin American centers, and Nigerian Brain
  consists of patients scanned in routine clinical practice in
  Nigeria, partly on low-field (0.3\,T) scanners. ADNI was
  launched in 2003 as a public-private partnership led by Principal
  Investigator Michael W. Weiner, MD, aiming to combine multi-modal
  biomarkers including MRI to measure the progression of mild cognitive
  impairment and early Alzheimer's disease (for up-to-date information,
  see \url{adni.loni.usc.edu}).

  We included participants diagnosed with AD and
  those identified as CN who had a T1-weighted scan at baseline.
  The labels followed each cohort's own diagnostic criteria. The source
  variables, mappings, diagnostic criteria, and participant flow are
  detailed in Appendix~A of the Supplementary Material.
  Table~\ref{tab:demographics}
  summarizes the characteristics of the dataset, including the
  number of samples, label distribution, age, sex and
  education level. Key image acquisition parameters are summarized in
  Table~A.2 (Appendix~A).
  All data are de-identified third-party data obtained from the
  cohort providers under their data use agreements; no new data were collected.

  \subsection{Image preprocessing}\label{sec:preprocessing}

  The scans were preprocessed by applying brain extraction using HD-BET
  \citep{isensee2019hdbet}, N4ITK bias field correction
  \citep{tustison2010n4}, and affine registration to the MNI template
  (1\,mm isotropic) using FSL FLIRT
  \citep{jenkinson2001flirt,jenkinson2012fsl}.
  After preprocessing, each scan was inspected visually on its middle
  axial, sagittal and coronal slices, and scans with severe
  preprocessing errors were excluded (Appendix~A.2).

  \section{Methods}\label{sec:methods}

\begin{figure*}[t]
    \centering
    \includegraphics[width=\textwidth]{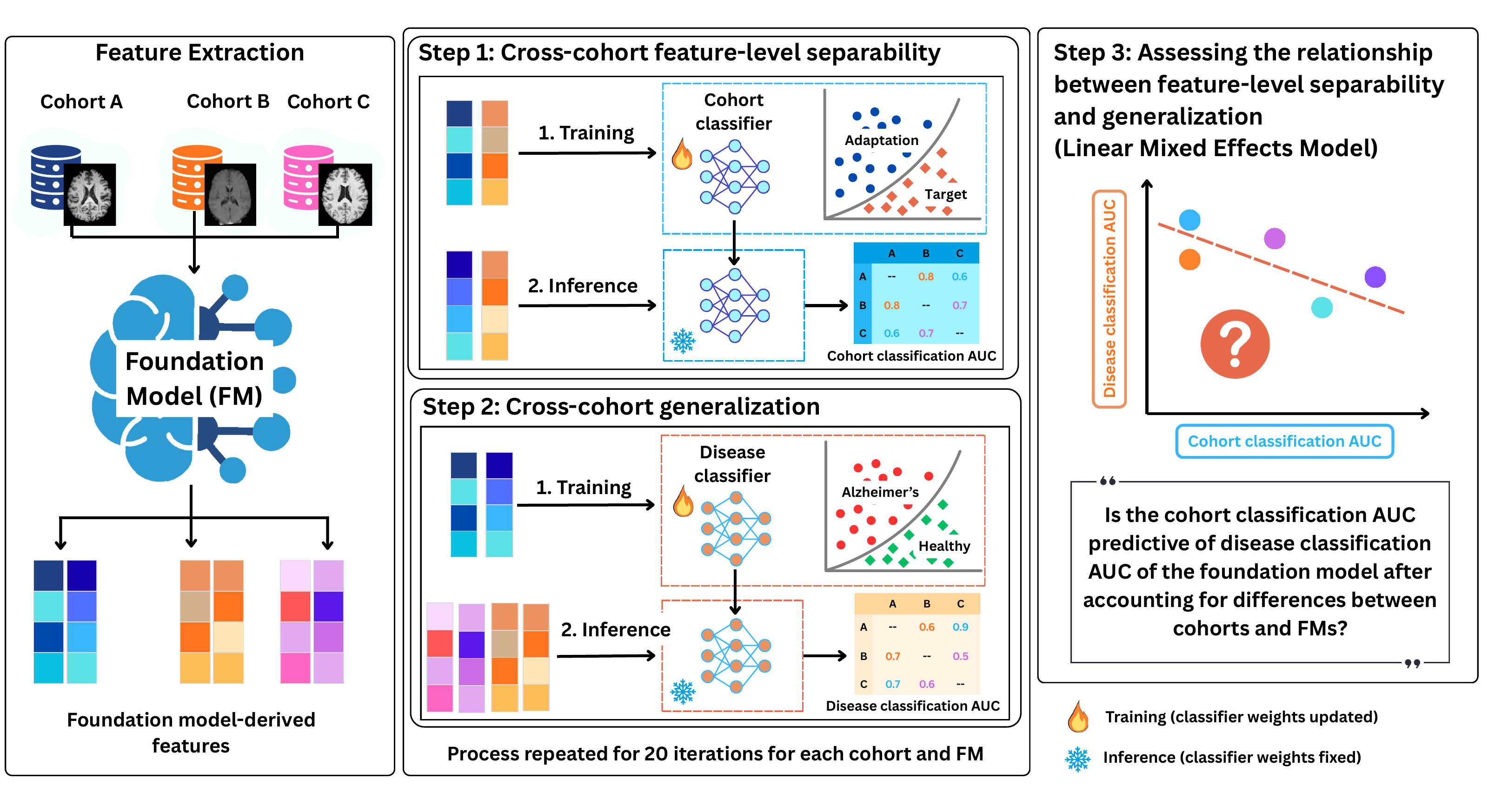}
    \caption{Overview of the framework to assess cross-cohort separability and
      its relationship to downstream generalization.
      First, features are extracted from the T1-weighted scans with each
      frozen foundation model (FM). In Step~1, cohort separability is quantified
      by training a linear cohort classifier
      on the features of the cognitively normal participants of two
      cohorts and evaluating it on held-out participants, yielding the
      cohort classification AUC. In Step~2, cross-cohort generalization
      is assessed by training a linear disease classifier (Alzheimer's
      disease vs.\ cognitively normal) on one cohort and evaluating it on each of
      the other cohorts as external test sets, yielding the disease
      classification AUC. Steps~1 and 2 are repeated for 20 iterations
      for each cohort and FM. In Step~3, a linear mixed-effects model
      relates the cohort classification AUC to the disease classification
      AUC to determine whether larger feature-level cohort separability
    is associated with reduced downstream performance.}\label{fig:overview}
  \end{figure*}

  To examine the association between feature-level cohort separability and
  downstream generalization, we developed a pipeline of three steps
  (Figure~\ref{fig:overview}; Algorithm~\ref{alg:pipeline}). Features
  are extracted from every scan with each frozen FM before running the pipeline
  (Section~\ref{sec:fms}). Linear probing is used as the adaptation method
  (Section~\ref{sec:probe}).
  The pipeline is described in detail in Section~\ref{sec:framework}.
  Section~\ref{sec:covariates} analyzes the association's
  sensitivity to demographic and acquisition differences,
  Section~\ref{sec:combat} looks into feature harmonization with ComBat, 
  Section~\ref{sec:pooling} is an ablation on pooling methods, and
  Section~\ref{sec:featurespace} analyzes the structure of the feature space.

  \subsection{Feature extraction}\label{sec:fms}

  We included six public medical FMs whose pretraining data
  include MRI and that can encode a whole 3D brain scan
  (Table~B.1). Four are
  volumetric (3D) encoders: SAM-Med3D,
  BrainIAC, 3DINO and nnFoundation (ViT). Medical-SAM2
  and Curia-2 encode 2D images; for these, each slice of the volume
  was encoded separately and the slice features were aggregated over
  the scan. Together, the six models cover four common pretraining
  strategies of medical FMs: supervised promptable segmentation
  (SAM-Med3D, Medical-SAM2), contrastive learning (BrainIAC),
  self-distillation (3DINO, Curia-2) and masked autoencoding
  (nnFoundation). BrainIAC was developed specifically for brain MRI;
  the other five are general-purpose radiology models.

  SAM-Med3D \citep{wang2025sammed3d} is a 3D promptable
  segmentation model trained on a collection of 22,000
  volumes from multiple modalities; we used the
  image encoder of its SAM-Med3D-turbo checkpoint. 
  BrainIAC
  \citep{tak2026brainiac} is a 3D vision transformer (ViT-B) pretrained
  on brain MRI scans of multiple sequences with contrastive
  learning. 
  3DINO \citep{xu2025dino3d} adapts
  the DINOv2 framework \citep{oquab2024dinov2} to 3D data and was used
  to pretrain a 3D ViT on approximately 100,000 multimodal 3D scans of
  more than ten organs. 
  Medical-SAM2 \citep{zhu2024medicalsam2} adapts
  SAM~2 \citep{ravi2025sam2} to medical images by treating a 3D scan as
  a video of 2D slices. 
  Curia-2 \citep{saporta2026curia2} adapts the DINOv2
  framework to radiological images. It was pretrained on
  routine CT and MRI examinations from one hospital (164 million CT and
  64 million MR images). We used its ViT-B/16 checkpoint. 
  nnFoundation \citep{harsy2026nnfoundation} is trained
  using masked autoencoding on 2.1 million CT, MRI and PET volumes from 125
  datasets, 72\% of which are MRI. We used its transformer variant nnFoundation
  (ViT) with 674 million parameters. 
  
  Each scan was preprocessed for each FM as specified by its developers
  or as in its pretraining (Appendix~B). 
  Except for 3DINO, the encoders return a set of token embeddings per
  scan (Table~B.1).
  In the main
  analysis, these were reduced to a single scan-level vector by mean
  pooling over all tokens; Section~\ref{sec:pooling} evaluates
  alternative pooling operators. 

  \subsection{Linear probing}\label{sec:probe}

  Both the cohort classifier of Step~1 (Section~\ref{sec:step1}) 
  and the AD classifier of Step~2 (Section~\ref{sec:step2})
  are linear probes trained on the frozen FM features, following the
  linear-evaluation protocol of DINOv2. A probe
  is a single linear layer (weights initialized from $\mathcal{N}(0,
  0.01^2)$, zero bias) followed by a sigmoid, trained with the binary
  cross-entropy loss without class weighting. We optimized the probes
  with Adam \citep{kingma2015adam}, for 250 iterations in Step~1 and 2000
  iterations in Step~2, with mini-batches of 64 samples and a learning rate
  decayed with a cosine schedule \citep{loshchilov2017sgdr}.
  The cohort probe used a fixed learning rate of $10^{-3}$. For the AD probe,
  the learning rate was selected from $\mathcal{H}=\{10^{-5},
    5\cdot10^{-5}, 10^{-4},
  5\cdot10^{-4}, 10^{-3}, 5\cdot10^{-3}, 10^{-2}\}$; the candidate probes were trained on the same stream of
  mini-batches.

  Classification performance is measured with the area under the receiver
  operating characteristic curve (AUC), the default multi-threshold metric
  recommended by Metrics Reloaded for image-level classification
  \citep{maierhein2024metrics}. The AUC is particularly suited to our setting
  because the AD prevalence differs widely between the cohorts, from 14.9\% in
  AIBL to 84.4\% in OASIS-4 (Table~\ref{tab:demographics}).

  \subsection{Association between cohort separability and
  generalization}\label{sec:framework}

  The association between cohort separability and cross-cohort
  generalization is assessed in three steps
  (Figure~\ref{fig:overview}; Algorithm~\ref{alg:pipeline}): the
  separability of each pair of cohorts is measured as the performance of a domain classifier
  (Step~1) and generalization is measured as the performance of an AD classification probe adapted on one
  cohort and tested externally on every other cohort (Step~2), and
  the two measures are related with a linear mixed-effects model (LMM) (Step~3). Steps~1 and 2 are repeated for $R=20$
  iterations, and in each iteration the same splits are used for every FM.

  \subsubsection{Step 1: Cohort separability}\label{sec:step1}

  To quantify cohort separability in the FM-derived feature space,
  we trained a linear probe that distinguishes the FM-derived
  features of two cohorts as a domain classifier. Domain classifiers
  are an established way to
  quantify the shift between two domains from unlabeled data
  (Section~\ref{sec:related:da}). 
  SPLIT \citep{glocker2023split} applies
  the same principle to frozen features to test which attributes they
  encode. Higher
  cohort classification performance indicates that the cohorts are more
  separable in the FM feature space. To minimize confounding
  factors (e.g., disease prevalence), this analysis
  used only CN participants.
  For each unordered pair of cohorts $(i, j)$ and iteration $r$, we
  sampled up to 150 CN participants without replacement from each of
  the two cohorts. The pooled sample was split into equal training and
  test halves, stratified by cohort. The cohort with fewer participants
  in the training half was then oversampled by repetition to the size
  of the other cohort, while the test half was left unchanged.
  The probe was trained on the oversampled training half to predict
  cohort membership, and its AUC
  on the test half quantifies the separability of the pair. 
  A separate probe was trained for each cohort pair, FM $m$ and iteration $r$.
  Separability is symmetric: $\Acoh_{r,m,ij} = \Acoh_{r,m,ji}$ denotes
  the cohort classification AUC of the pair $(i,j)$ for FM $m$ in iteration $r$.

  \subsubsection{Step 2: Cross-cohort generalization}\label{sec:step2}

  We evaluated the generalization of the FM-derived features by
  assessing their performance in the downstream diagnostic task (AD
  vs.\ CN). We adopted a leave-one-cohort-in strategy in which a linear probe
  was trained on the features extracted by FM $m$ from a single adaptation cohort and
  subsequently evaluated on the remaining five cohorts as external test
  sets. In each iteration $r$, the adaptation cohort $s$ was split into a
  training (70\%) and a held-out validation (30\%) set, stratified by diagnosis.
  One probe per candidate learning rate was trained on the training
  set, and the probe with the highest AUC on the validation set was
  retained. Its AUC on the validation set is reported as internal
  performance, and its AUC on each complete external cohort $t$ is 
  reported as external performance $\Adis_{r,m,st}$.
  Because the validation set is also used to select
  the learning rate, the internal AUC is slightly optimistic; the
  external AUCs, which are the outcome of the association analysis, are
  not affected.

  \begin{algorithm*}[t]
    \caption{Cohort separability and cross-cohort disease
      classification (Steps 1 and 2 of Figure~\ref{fig:overview}) and
    assembly of the observations for Step 3.}\label{alg:pipeline}
    \begin{algorithmic}[1]
      \Require Cohorts $\mathcal{C}=\{C_1,\dots,C_6\}$; foundation
      models $\mathcal{F}=\{f_1,\dots,f_6\}$; for each
      $f\in\mathcal{F}$ and $C_k\in\mathcal{C}$, features and labels
      $\mathcal{D}^{f}_{k}=\{(\mathbf{x}^{f}_{s},y_s)\}_{s\in C_k}$,
      $y_s\in\{\text{AD},\text{CN}\}$; number of CN participants per
      cohort $N^{\mathrm{CN}}_{k}$; maximum number of CN participants
      sampled per cohort $n_{\max}=150$; learning-rate grid
      $\mathcal{H}$; number of iterations $R=20$
      \Ensure Table $\bar{\mathcal{T}}$ with one row per foundation
      model and ordered (adaptation, test) cohort pair
      \For{$r=1$ \textbf{to} $R$}
      \Statex \hspace{\algorithmicindent}\textit{Step 0: draw samples
      and splits, shared by every $f\in\mathcal{F}$}
      \For{\textbf{each} unordered pair $(i,j)$ with $1\le i<j\le 6$}
      \State $S_i\gets$ sample $\min(N^{\mathrm{CN}}_{i},n_{\max})$ CN
      participants from $C_i$ without replacement; $S_j\gets$ idem from $C_j$
      \State Split $S_i\cup S_j$ into $S^{\mathrm{tr}}_{r,ij}$ and
      $S^{\mathrm{te}}_{r,ij}$ (50\%/50\%, stratified by cohort)
      \State $\tilde{S}^{\mathrm{tr}}_{r,ij}\gets
      S^{\mathrm{tr}}_{r,ij}$ with the smaller cohort oversampled by
      repetition \Comment{$S^{\mathrm{te}}_{r,ij}$ is left unchanged}
      \EndFor
      \For{$i=1$ \textbf{to} $6$}
      \State Split $C_i$ into $C^{\mathrm{tr}}_{r,i}$ and
      $C^{\mathrm{val}}_{r,i}$ (70\%/30\%, stratified by diagnosis)
      \EndFor
      \For{\textbf{each} $f\in\mathcal{F}$}
      \Statex
      \hspace{\algorithmicindent}\hspace{\algorithmicindent}\textit{Step
      1: cohort classification}
      \For{\textbf{each} unordered pair $(i,j)$ with $1\le i<j\le 6$}
      \State Train linear probe $g_{ij}$ on
      $\{(\mathbf{x}^{f}_{s},c_s)\}_{s\in\tilde{S}^{\mathrm{tr}}_{r,ij}}$,
      where $c_s\in\{i,j\}$ is the cohort of participant $s$
      \State
      $\mathbf{P}^{\mathrm{coh}}_{r,f}[i,j]\gets\mathrm{AUC}\big(g_{ij},\{(\mathbf{x}^{f}_{s},c_s)\}_{s\in
      S^{\mathrm{te}}_{r,ij}}\big)$; \;
      $\mathbf{P}^{\mathrm{coh}}_{r,f}[j,i]\gets\mathbf{P}^{\mathrm{coh}}_{r,f}[i,j]$
      \EndFor
      \Statex
      \hspace{\algorithmicindent}\hspace{\algorithmicindent}\textit{Step
      2: disease classification}
      \For{$i=1$ \textbf{to} $6$}
      \State Train one linear probe $h^{\eta}_{i}$ per learning rate
      $\eta\in\mathcal{H}$ on $\{(\mathbf{x}^{f}_{s},y_s)\}_{s\in
      C^{\mathrm{tr}}_{r,i}}$
      \State $h_i\gets h^{\eta^*}_{i}$ with
      $\eta^*=\arg\max_{\eta\in\mathcal{H}}\mathrm{AUC}\big(h^{\eta}_{i},C^{\mathrm{val}}_{r,i}\big)$;
      \;
      $\mathbf{P}^{\mathrm{dis}}_{r,f}[i,i]\gets\mathrm{AUC}\big(h_{i},C^{\mathrm{val}}_{r,i}\big)$
      \Comment{internal validation}
      \For{\textbf{each} $j\ne i$}
      \State
      $\mathbf{P}^{\mathrm{dis}}_{r,f}[i,j]\gets\mathrm{AUC}\big(h_{i},\mathcal{D}^{f}_{j}\big)$
      \Comment{external test}
      \EndFor
      \EndFor
      \EndFor
      \EndFor
      \Statex \textit{Observations of Step 3: average over the iterations}
      \For{\textbf{each} $f\in\mathcal{F}$ and ordered pair $(k,l)$
      with $k\ne l$}
      \State Append
      $\big(f,\,C_k,\,C_l,\,\tfrac{1}{R}\sum_{r}\mathbf{P}^{\mathrm{coh}}_{r,f}[k,l],\,\tfrac{1}{R}\sum_{r}\mathbf{P}^{\mathrm{dis}}_{r,f}[k,l]\big)$
      to $\bar{\mathcal{T}}$
      \EndFor
      \State \Return $\bar{\mathcal{T}}$ \Comment{$|\mathcal{F}|\cdot
      6\cdot 5=180$ rows, the observations of Eq.~(\ref{eq:lmm})}
    \end{algorithmic}
  \end{algorithm*}

  \subsubsection{Step 3: Linear mixed-effects model}\label{sec:step3}

  We investigated whether feature-level cohort separability was
  associated with downstream generalization in AD classification. For each
  FM $m$, adaptation cohort $s$, test cohort $t\ne s$ and iteration $r$,
  Steps~1 and 2 provide two measures: the separability of the two cohorts,
  $\Acoh_{r,m,st}$, and the external AD classification AUC, $\Adis_{r,m,st}$.
  We averaged both measures over the $R=20$ iterations:
  \begin{equation}\label{eq:avg}
    \mAcoh_{m,st}=\frac{1}{R}\sum_{r=1}^{R}\Acoh_{r,m,st},\qquad
    \mAdis_{m,st}=\frac{1}{R}\sum_{r=1}^{R}\Adis_{r,m,st}.
  \end{equation}
  This gives one observation per combination of FM, adaptation cohort and
  test cohort (6 FMs $\times$ 6
  adaptation cohorts $\times$ the 5 other cohorts as test
  cohorts $=180$ observations). To examine the
  relationship between cohort separability and downstream generalization, 
  we fitted the LMM:
  \begin{equation}\label{eq:lmm}
    \mAdis_{m,st} = \beta_0 + \beta_1\,\mAcoh_{m,st} + u_m + v_s + w_t
    + \varepsilon_{m,st},
  \end{equation}
  with $u_m\sim\mathcal{N}(0,\tau^2_{\mathrm{m}})$,
  $v_s\sim\mathcal{N}(0,\tau^2_{\mathrm{adaptation}})$,
  $w_t\sim\mathcal{N}(0,\tau^2_{\mathrm{test}})$ and
  $\varepsilon_{m,st}\sim\mathcal{N}(0,\sigma^2)$, where $\tau^2_{\mathrm{m}}$,
  $\tau^2_{\mathrm{adaptation}}$ and $\tau^2_{\mathrm{test}}$ are the
  variances of the random intercepts of the FM, the adaptation cohort and
  the test cohort, respectively, and $\sigma^2$ is the residual variance. In this framework,
  the cohort separability is a fixed effect, and $\beta_1<0$ indicates
  that larger separability between cohorts in the FM feature space is
  associated with lower AD classification performance. To account for
  the hierarchical nature of the data, we included crossed random
  intercepts for the FM, the adaptation cohort and the test cohort.
  Model fit was
  evaluated using the marginal $R^2$ (variance explained by the fixed
  effect of cohort separability) and the conditional $R^2$ (variance
  explained by both fixed and random effects).

  Two additional analyses were performed to further assess the robustness of the association. First,
  we used a Mantel-type permutation test \citep{mantel1967} that
  does not rely on the assumptions of the LMM (Appendix~D). 
  Second, Nigerian Brain differs most from
  the other cohorts in demographics and scanning equipment, and it is the smallest cohort
  (Tables~\ref{tab:demographics} and A.2). 
  To assess whether the association also holds
  among more similar cohorts, we refitted Eq.~(\ref{eq:lmm}) after
  excluding all observations in which Nigerian Brain is the adaptation or
  the test cohort ($6\times5\times4=120$ observations).

  \subsection{Sensitivity to demographic and acquisition
  differences}\label{sec:covariates}

  Cohort separability may reflect differences in the demographic and
  acquisition characteristics of the cohorts. We therefore quantified, for each
  cohort pair, the differences in sex, age, magnetic field strength and
  scanner manufacturer between the two CN samples drawn for the cohort
  probe in Step~1, so that the covariates describe the same scans as
  the separability. For the categorical variables (sex, field strength
  and manufacturer), we computed the Jensen--Shannon divergence (JSD)
  between the distributions $P$ and $Q$ of the two samples:
  \begin{equation}\label{eq:jsd}
    \mathrm{JSD}(P\,\|\,Q)=\tfrac{1}{2}\,\mathrm{KL}(P\,\|\,M)+\tfrac{1}{2}\,\mathrm{KL}(Q\,\|\,M),
  \end{equation}
  where $M=\tfrac{1}{2}(P+Q)$ and KL denotes the Kullback--Leibler
  divergence. With base-2 logarithms, the JSD is symmetric, bounded
  between 0 (identical distributions) and 1, and well defined when a
  category is absent from one of the samples. For age, we
  computed the 1-Wasserstein distance between the two age distributions
  (in years). Missing values were ignored per variable. Each measure
  was averaged over the 20 iterations, standardized to zero mean and
  unit variance over the 180 observations, and added as a fixed-effect
  covariate to Eq.~(\ref{eq:lmm}) in three models: with the demographic
  covariates (sex and age), with the acquisition covariates (field
  strength and manufacturer), and with both.

  \subsection{Feature harmonization with ComBat}\label{sec:combat}

  To test whether removing cohort-specific information from the
  features improves cross-cohort AD classification, we harmonized the
  features with ComBat \citep{johnson2007combat}. ComBat models feature $c$ of a scan from cohort $k$ as
  \begin{equation}\label{eq:combat}
    x_{c}=\alpha_c+\mathbf{z}^{\top}\boldsymbol{\beta}_c+\gamma_{kc}+\delta_{kc}\,\varepsilon_{c},\qquad
    \varepsilon_{c}\sim\mathcal{N}(0,\sigma_c^2),
  \end{equation}
  where $\alpha_c$ is the overall mean of the feature, $\mathbf{z}$ the
  vector of biological covariates of the scan with coefficients
  $\boldsymbol{\beta}_c$, and $\gamma_{kc}$ and $\delta_{kc}$ the additive
  and multiplicative effects of cohort $k$ on the feature. The cohort effects
  are estimated with parametric empirical Bayes, which shrinks the
  feature-wise estimates of each cohort towards a prior estimated across all
  features, and are then removed while the covariate effects are preserved:
  \begin{equation}\label{eq:combat2}
    x^{\mathrm{ComBat}}_{c}=\frac{x_{c}-\hat{\alpha}_c-\mathbf{z}^{\top}\hat{\boldsymbol{\beta}}_c-\gamma^{*}_{kc}}{\delta^{*}_{kc}}+\hat{\alpha}_c+\mathbf{z}^{\top}\hat{\boldsymbol{\beta}}_c,
  \end{equation}
  where $\gamma^{*}_{kc}$ and $\delta^{*}_{kc}$ are the empirical Bayes
  estimates of the cohort effects. We applied ComBat to the scan-level
  features of each FM with two sets of covariates: (i) sex, and (ii)
  sex and age, with the scans without a recorded age
  assigned the median age of their cohort. Age is strongly related to
  brain morphology and to AD, and it
  differs between cohorts, so harmonizing without it removes biological
  and technical differences between cohorts, whereas
  preserving it keeps age-related differences that the cohort probe can
  exploit. For each FM, the harmonization was fitted once on all scans
  of the six cohorts. 
  Steps~1--3 were
  repeated on the harmonized features, and we compared the cohort
  separability and external AD classification AUCs, and
  the slope $\beta_1$ of Eq.~(\ref{eq:lmm}) between the original and
  the harmonized features.

  \subsection{Pooling ablation}\label{sec:pooling}

  Mean pooling over all tokens, used in the main analysis, may dilute
  localized information. We
  therefore repeated Steps~1--3 with two alternative operators: max pooling,
  $f_c=\max_{n}x_{n,c}$, and generalized-mean (GeM) pooling
  \citep{radenovic2019gem},
  \begin{equation}\label{eq:gem}
    f_c=\Big(\frac{1}{N}\sum_{n=1}^{N}\max(x_{n,c},\epsilon)^{p}\Big)^{1/p},
  \end{equation}
  where $x_{n,c}$ is channel $c$ of token $n$, $N$ the number of tokens
  of the scan, $p=3$ and $\epsilon=10^{-6}$. GeM interpolates between
  mean ($p=1$) and max ($p\to\infty$) pooling. 
  The ablation covers the five FMs that require pooling;
  3DINO, which returns a single class-token embedding, was excluded.
  For each pooling operator, we compared the cohort separability
  and external AD classification AUCs, and the slope $\beta_1$
  of Eq.~(\ref{eq:lmm}) fitted on the $5\times6\times5=150$
  observations of these five FMs.

  \subsection{Analysis of the feature space}\label{sec:featurespace}

  To inspect the structure of the feature space, we projected the
  features of all 3095 scans into two dimensions with t-distributed
  stochastic neighbor embedding \citep[t-SNE;][]{maaten2008tsne} separately for each FM.

  To quantify the differences between groups of scans of the same cohort
  and diagnosis, 
  (at most 150 scans per group, sampled once for all FMs),
  we computed the squared 2-Wasserstein distance $W_2^2(A,B)$ between
  two groups $A$ and $B$ with exact optimal transport and a squared
  Euclidean ground cost \citep{peyre2019computational}. To make the
  distances comparable across FMs, we used the relative distance
  \begin{equation}\label{eq:w2rel}
    d(A,B)=\frac{W_2^2(A,B)-\overline{W}{}_2^2(A,B)}{\operatorname{tr}\boldsymbol{\Sigma}_A+\operatorname{tr}\boldsymbol{\Sigma}_B},
  \end{equation}
  where $\overline{W}{}_2^2(A,B)$ is the mean distance over 20 random
  reassignments of the pooled scans of $A$ and $B$ to two groups, and
  $\boldsymbol{\Sigma}_A$ and $\boldsymbol{\Sigma}_B$ are the covariance
  matrices of their features; a distance of 0 indicates no difference
  beyond sampling variability.
  To compare the cohort differences with the disease differences, 
  we computed for each pair of cohorts $(i,j)$ the ratio:
  \begin{equation}\label{eq:ratio}
    r_{ij}=\frac{d\big(\mathrm{CN}_i,\mathrm{CN}_j\big)}
    {\tfrac{1}{2}\big[d\big(\mathrm{CN}_i,\mathrm{AD}_i\big)+d\big(\mathrm{CN}_j,\mathrm{AD}_j\big)\big]},
  \end{equation}
  where $\mathrm{CN}_i$ and $\mathrm{AD}_i$ denote the groups of CN and
  AD participants of cohort $i$ and $d$ is the relative distance of
  Eq.~(\ref{eq:w2rel}). The numerator measures how far apart the CN
  participants of the two cohorts are, i.e., the cohort difference in the
  absence of disease, and the denominator measures how far apart the AD
  and CN participants of the same cohort are. A ratio above 1 thus
  indicates that, in the feature space of the FM, the CN participants of
  two cohorts differ more from each other than the AD and CN participants
  of the same cohort, and a ratio below 1 indicates the opposite. For
  each FM, we summarized the ratios by their median over the 15 cohort
  pairs.

  \subsection{Implementation details}\label{sec:implementation}

  Feature extraction and classification were implemented using PyTorch
  v2.3.1 and were executed on NVIDIA A100 GPUs. The LMMs
  were fitted in R v4.6.1 called from Python through rpy2.
  Optimal transport distances were computed with the POT library
  \citep{flamary2021pot} and t-SNE with scikit-learn. ComBat was
  implemented following the neuroCombat formulation of
  \citet{fortin2017dti}. The code is available at
  \url{https://gitlab.com/radiology/neuro/cross-cohort-fm-generalizability}.

  \section{Results}\label{sec:results}
  \begin{figure*}[t]
    \centering
    \includegraphics[width=\textwidth]{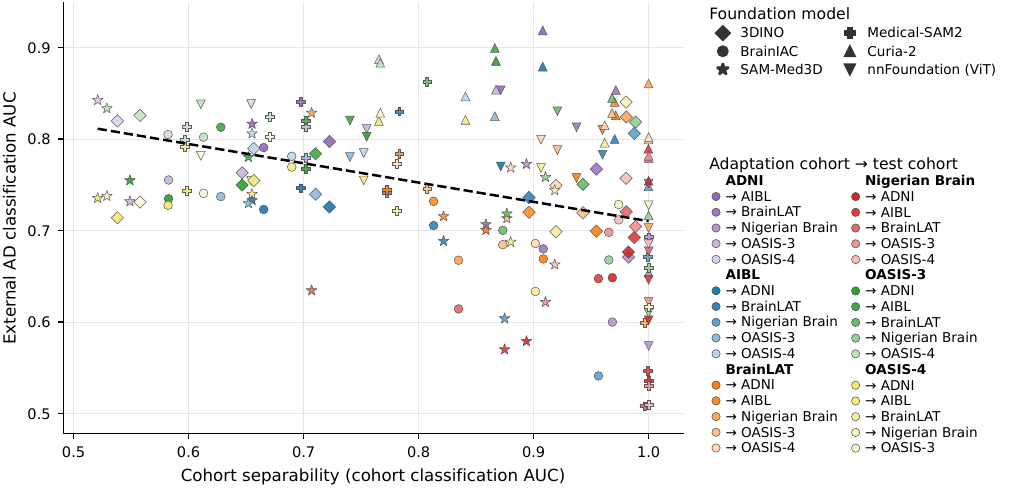}
    \caption{External AD classification AUC versus cohort classification
      AUC for every FM and ordered (adaptation, test) cohort pair, averaged
      over 20 iterations. Marker shape indicates the FM, color the
      adaptation cohort and shade the test cohort. The dashed line shows
      the fixed-effect slope of the linear mixed-effects model
    ($\beta_1=-0.21$, $p<0.001$).}\label{fig:scatter}
  \end{figure*}

  \subsection{Cohort separability and
  generalization}\label{sec:res:assoc}

  All six FMs showed a drop in AD classification performance when the
  linear probe was applied to the external target cohorts compared
  to the internal validation AUC of the adaptation cohort
  (Figure~C.1). Averaged over the
  adaptation cohorts, the internal AUC ranged from 0.80 (BrainIAC) to
  0.89 (Curia-2) and the external AUC from 0.71 (BrainIAC) to 0.82
  (Curia-2), corresponding to a mean drop of 0.09 AUC (range 0.05 for
  3DINO to 0.12 for Medical-SAM2).

  The LMM of Eq.~(\ref{eq:lmm}) revealed a
  significant negative association between cohort separability and
  cross-cohort AD classification performance ($\beta_1=-0.21$, 95\% CI
  $[-0.29,-0.13]$, $p<0.001$): an increase of 0.1 in the cohort
  classification AUC between the adaptation and the test cohort was
  associated with a decrease of 0.021 in the external AD classification
  AUC. The fixed effect of cohort separability accounted for 13.1\% of
  the variance (marginal $R^2=0.131$), while the full model, including
  the random effects of the FM and of the adaptation and test cohorts,
  explained 66.1\% of the variance (conditional $R^2=0.661$). Among the
  random effects, the FM accounted for the largest share of the variance
  ($\tau^2_{\mathrm{m}}=2.7\times10^{-3}$), followed by the adaptation
  cohort ($1.1\times10^{-3}$) and the test cohort ($0.3\times10^{-3}$).
  This association was confirmed by the cohort-relabeling permutation
  test ($\bar{\rho}=-0.31$, $p=0.035$; Appendix~D).

  Figure~\ref{fig:scatter} supports these findings, showing a negative
  trend between cohort separability and AD classification performance.
  Cohort pairs with low separability, such as ADNI and OASIS-4 
  (mean cohort AUC 0.60 over the FMs), generally
  showed higher cross-cohort AD classification performance.
  In contrast, pairs involving BrainLAT or Nigerian Brain were highly
  separable (mean cohort AUC 0.87--0.98) and yielded the lowest external
  AUCs. The negative trend was observed for all six FMs (Spearman $\rho$
  between $-0.22$ for 3DINO and $-0.71$ for BrainIAC), although the
  absolute AUCs differed between FMs, with Curia-2 reaching the highest
  external AUCs. Excluding the Nigerian Brain cohort reduced the slope and the
  variance explained by cohort separability ($\beta_1=-0.09$, 95\% CI
  $[-0.16,-0.02]$, marginal $R^2=0.039$), but the association remained
  significant ($p=0.018$).

  \subsection{Sensitivity to demographic and acquisition
  differences}\label{sec:res:covariates}

  \begin{table*}[width=\textwidth,cols=9,pos=t]
    \caption{Association between cohort separability and external AD
      classification AUC after adjusting for the demographic and
      acquisition differences between the cohorts
      (Section~\ref{sec:covariates}). Each model is an LMM of
      Eq.~(\ref{eq:lmm}) fitted on the 180 observations, with the
      covariates added as fixed effects. $\beta$: fixed-effect estimate;
      $p$: Satterthwaite $p$-value; --: covariate not in the model. The
      covariates are standardized, so their estimates are the change in
      AUC per standard deviation of the covariate. JSD: Jensen--Shannon
    divergence; $W_1$: 1-Wasserstein distance.}\label{tab:covariates}
    \begin{tabular*}{\tblwidth}{@{}P{112pt}*{8}{Q{40pt}}@{}}
      \toprule
      & \multicolumn{2}{c}{Main model} & \multicolumn{2}{c}{+ Demographic}
      & \multicolumn{2}{c}{+ Acquisition}
      & \multicolumn{2}{c}{\makecell{+ Demographic\\ and acquisition}} \\
      \cmidrule(lr){2-3} \cmidrule(lr){4-5} \cmidrule(lr){6-7} \cmidrule(l){8-9}
      Fixed effect & $\beta$ & $p$ & $\beta$ & $p$ & $\beta$ & $p$ &
      $\beta$ & $p$ \\
      \midrule
      Cohort separability & $-$0.211 & $<$0.001 & $-$0.143 & 0.001 &
      $-$0.183 & $<$0.001 & $-$0.163 & 0.001 \\[2pt]
      \multicolumn{9}{@{}l}{\textit{Demographic differences}} \\
      \quad Sex (JSD) & \multicolumn{2}{c}{--} & 0.015 & 0.084 &
      \multicolumn{2}{c}{--} & 0.016 & 0.094 \\
      \quad Age ($W_1$) & \multicolumn{2}{c}{--} & $-$0.053 &
      $<$0.001 & \multicolumn{2}{c}{--} & $-$0.062 & $<$0.001 \\[2pt]
      \multicolumn{9}{@{}l}{\textit{Acquisition differences}} \\
      \quad Field strength (JSD) & \multicolumn{2}{c}{--} &
      \multicolumn{2}{c}{--} & $-$0.016 & 0.315 & 0.016 & 0.345 \\
      \quad Manufacturer (JSD) & \multicolumn{2}{c}{--} &
      \multicolumn{2}{c}{--} & 0.007 & 0.598 & $-$0.003 & 0.825 \\
      \midrule
      Marginal $R^2$ & \multicolumn{2}{c}{0.131} &
      \multicolumn{2}{c}{0.364} & \multicolumn{2}{c}{0.152} &
      \multicolumn{2}{c}{0.349} \\
      Conditional $R^2$ & \multicolumn{2}{c}{0.661} &
      \multicolumn{2}{c}{0.715} & \multicolumn{2}{c}{0.644} &
      \multicolumn{2}{c}{0.713} \\
      \bottomrule
    \end{tabular*}
  \end{table*}

  Table~\ref{tab:covariates} summarizes the LMMs extended with the
  demographic and acquisition differences between the cohorts. 
  
  Adding the covariates
  decreased the slope of cohort separability, from $\beta_1=-0.21$ in
  the main model to $-0.14$ with the demographic covariates, $-0.18$ with
  the acquisition covariates and $-0.16$ with both. The association
  remained significant in all models ($p\le0.001$). Of the covariates,
  only the age difference was significantly associated with the external
  AD classification AUC ($\beta=-0.053$; $p<0.001$  in the model with demographic covariates, 
  $\beta=-0.062$; $p<0.001$ in the full model). Including demographic covariates raised
  the marginal $R^2$ from 0.131 to 0.364, whereas the acquisition
  covariates raised it to 0.152 compared to 0.131 in the main model. The age difference was largest for
  the pairs that include Nigerian Brain, whose participants are
  considerably younger than those of the other cohorts
  (Table~\ref{tab:demographics}). The differences in sex,
  field strength and
  manufacturer were not significantly associated with the external AUC
  ($p\ge0.08$).

  \subsection{Feature harmonization with ComBat}\label{sec:res:combat}

\begin{figure*}[t]
    \centering
    \includegraphics[width=\textwidth]{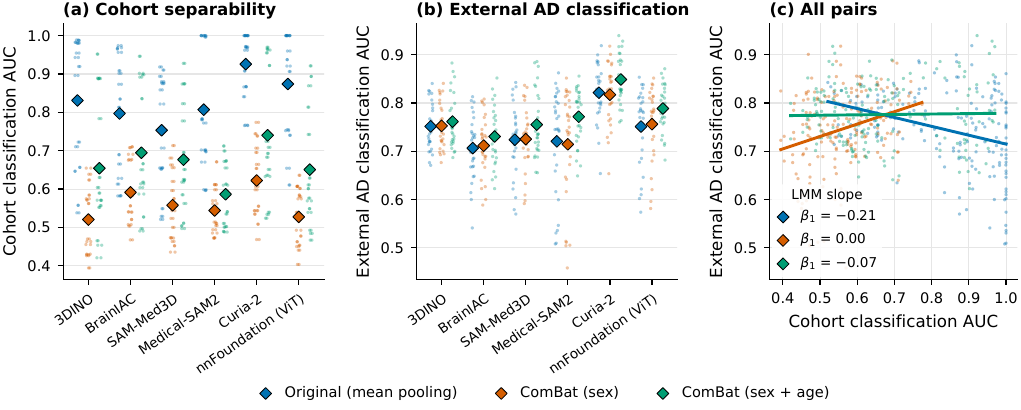}
    \caption{Original features compared with the features harmonized with
      ComBat using sex, or sex and age, as covariates (mean pooling).
      (a)~Cohort classification AUC and (b)~external AD classification AUC
      per FM; small dots are the (adaptation, test) cohort pairs, averaged
      over 20 iterations, and diamonds their mean. (c)~External AD
      classification AUC versus cohort classification AUC for all pairs and
      FMs, with an ordinary least-squares line per feature set; the legend
      gives the slope $\beta_1$ of the LMM of Eq.~(\ref{eq:lmm}) for each
    feature set.}\label{fig:combat}
  \end{figure*}

  Figure~\ref{fig:combat} compares the original features with the features
  harmonized with ComBat.
   
  Harmonization with sex as covariate reduced the
  cohort separability from a mean cohort classification AUC of 0.83 to
  0.56, with a reduction for every FM (Figure~\ref{fig:combat}a).
  The external AD classification AUC, however,
  did not change (mean 0.75 for both feature sets; Figure~\ref{fig:combat}b).
  After this harmonization, cohort separability was
  no longer associated with the external AUC ($\beta_1=0.00$, 95\% CI
  $[-0.17,0.17]$, $p=0.98$; Figure~\ref{fig:combat}c).

  Harmonization with sex and age as covariates reduced the cohort
  separability less, to a mean cohort classification AUC of 0.67, 
  and slightly increased the mean external
  AUC from 0.75 to 0.78, with a gain for all six FMs, mostly for the pairs that 
  include Nigerian Brain. These pairs also remained
  highly separable after harmonization (mean cohort AUC 0.85, compared
  with 0.58 for the other pairs). With these features, the
  association between cohort
  separability and external AUC was not significant
  ($\beta_1=-0.07$, 95\% CI $[-0.13,0.00]$, $p=0.058$).

  \subsection{Pooling ablation}\label{sec:res:pooling}

\begin{figure*}[t]
    \centering
    \includegraphics[width=\textwidth]{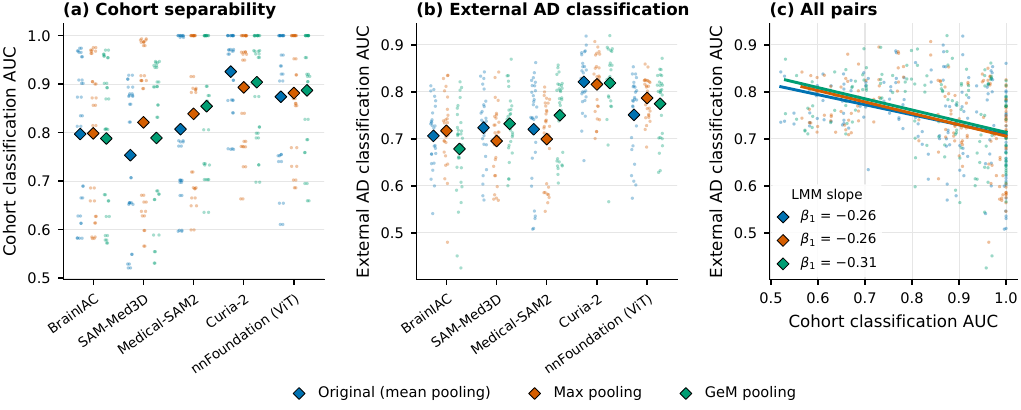}
    \caption{Mean pooling compared with max and GeM pooling for the five
      FMs that require pooling (3DINO, which returns a class token, is
      excluded). (a)~Cohort classification AUC and (b)~external AD
      classification AUC per FM; small dots are the (adaptation, test)
      cohort pairs, averaged over 20 iterations, and diamonds their mean.
      (c)~External AD classification AUC versus cohort classification AUC
      for all pairs and FMs, with an ordinary least-squares line per pooling
      operator; the legend gives the slope $\beta_1$ of the LMM of
      Eq.~(\ref{eq:lmm}), fitted on the 150 observations of these five
    FMs, for each operator.}\label{fig:pooling}
  \end{figure*}

  Figure~\ref{fig:pooling} compares mean pooling with max and GeM pooling
  for the five FMs that require pooling 
  (SAM-Med3D, Medical-SAM2, Curia-2, BrainIAC and nnFoundation). 
  
  The pooling operator had little
  effect on the cohort separability (mean cohort classification AUC 0.83
    with mean, 0.85 with max and 0.84 with GeM pooling;
  Figure~\ref{fig:pooling}a). External AD classification AUCs were also similar
  (0.75 with mean, 0.74 with max and 0.75 with GeM pooling;
  Figure~\ref{fig:pooling}b). The change in
  external AUC ranged from $-0.03$ to $+0.04$ depending on the FM, and
  neither max nor GeM pooling improved the results for all FMs. 
  The association between cohort separability and external AUC was
  negative and significant with all three operators (mean: $\beta_1=-0.26$; max:
    $\beta_1=-0.26$; GeM:
    $\beta_1=-0.31$; with all $p<0.001$;
  Figure~\ref{fig:pooling}c).

  \subsection{Analysis of the feature space}\label{sec:res:featurespace}

    \begin{figure*}[p]
    \centering
    \includegraphics[width=\textwidth]{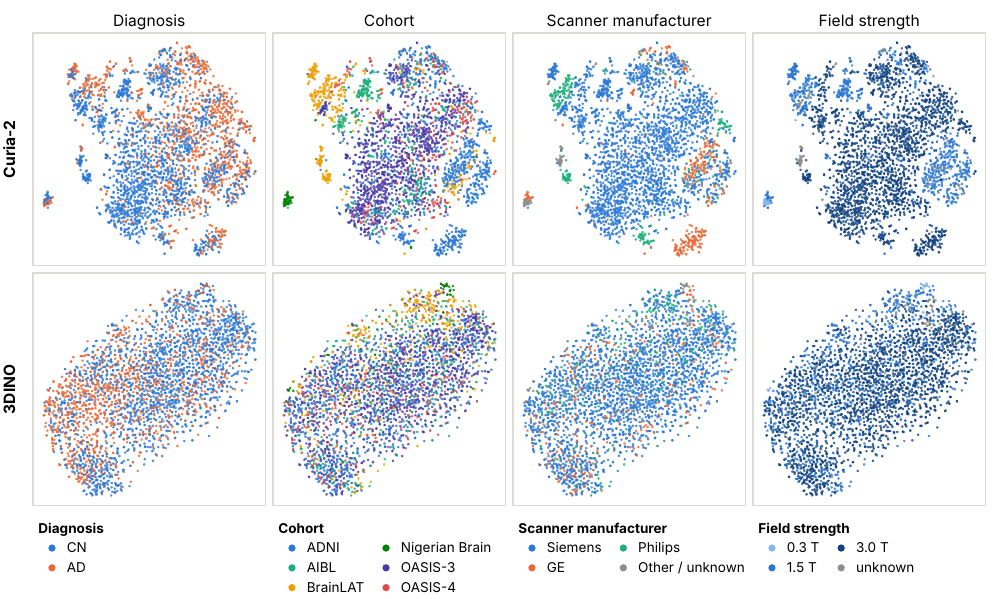}
    \caption{t-SNE embeddings of the features of all 3095 scans for the two
      FMs with the highest mean external AD classification AUC, colored by
      diagnosis, cohort, scanner manufacturer and magnetic field
    strength.}\label{fig:tsne}

    \vspace{1.5em}

    \includegraphics[width=\textwidth]{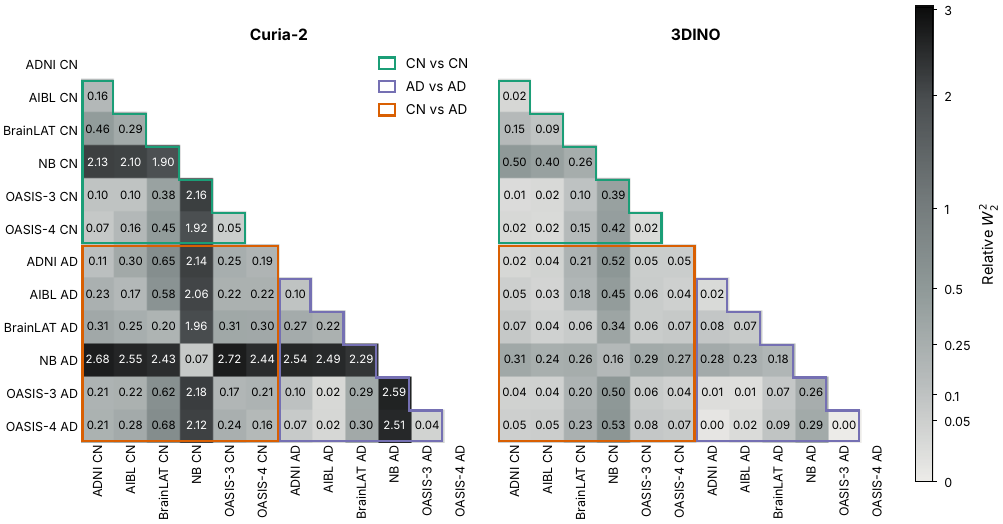}
    \caption{Relative 2-Wasserstein distances between
      the groups of scans of each cohort and diagnosis for Curia-2
      and 3DINO. The outlines mark
      the distances between CN groups (green), between AD groups (purple)
      and between CN and AD groups (orange). The color scale (square root)
      is shared by all heat maps. NB: Nigerian
    Brain.}\label{fig:w2}
  \end{figure*}

  Figure~\ref{fig:tsne} shows the t-SNE plots of the two FMs with the
  highest mean external AUC, Curia-2 and 3DINO; those of the other FMs
  are shown in Appendix~E. 
  
  For Curia-2, the scans
  formed clusters that largely corresponded to the cohorts with separate clusters for
  the Nigerian Brain and BrainLAT cohorts. Within a cohort, the scans tended to cluster by scanner manufacturer. 
  For 3DINO, the scans formed a
  single cluster in which the cohorts largely overlapped, except for the
  BrainLAT and Nigerian Brain scans at its edge. For both FMs, the AD and
  CN scans overlapped, but the AD scans were concentrated in parts of the embedding.

  Figure~\ref{fig:w2} quantifies these differences with the
  2-Wasserstein distances of Eq.~(\ref{eq:w2rel}). For both FMs, the
  groups of Nigerian Brain were far from all other groups
  (1.90--2.72 for Curia-2 and 0.18--0.53 for 3DINO). In contrast, the AD
  groups of ADNI, AIBL and the OASIS cohorts were at most as far from each
  other (up to 0.10 for Curia-2 and 0.02 for 3DINO) as from the CN group
  of their own cohort (at least 0.11 for Curia-2 and 0.02 for 3DINO). 
  Over the 15 cohort pairs, the median ratio between the distance separating the CN groups of two
  cohorts and the AD-versus-CN distance within these cohorts was above 1
  for all six FMs, from 1.13 for BrainIAC to 5.55 for nnFoundation (ViT)
  (2.07 for Curia-2 and 2.05 for 3DINO). Without the Nigerian Brain
  cohort, the median ratio fell below 1 for 3DINO (0.66), SAM-Med3D (0.44)
  and BrainIAC (0.24), but remained above 1 for Curia-2 (1.09),
  Medical-SAM2 (2.99) and nnFoundation (ViT) (4.63). 
  Harmonization with
  ComBat (sex) reduced the median ratio for every FM, to below 1 for all
  FMs except Medical-SAM2 (1.36) and nnFoundation (ViT) (1.53), and the
  cohort clusters in the t-SNE embeddings largely disappeared for most FMs after harmonization
  (Appendix~E).

  \section{Discussion}\label{sec:discussion}

  This study examined how feature-level separability between the
  adaptation and test cohorts affects the generalization of medical FMs
  in the downstream task of AD classification, using cohorts that range
  from research cohorts to clinical cohorts from underrepresented
  populations. Linear probes trained on
  frozen FM features had reduced performance when applied to unseen cohorts,
  and this decrease was larger when the adaptation and test cohorts were more
  separable in the FM feature space. The association was found
  for all six FMs and remained after adjusting for
  demographic and acquisition differences between the cohorts. Removing
  the cohort separability with ComBat harmonization did not
  improve cross-cohort generalization.

  \subsection{FMs and cross-cohort heterogeneity}

  Our results show that the evaluated FMs encode cohort-specific
  information in their extracted features, as a linear probe trained on these
  features to distinguish between participants from different cohorts achieved 
  excellent accuracy. This finding is in line with prior
  work showing that the features of computational pathology FMs encode
  institution-specific information
  \citep{lin2025institution}, and that
  FM-derived embeddings of brain MRIs of the same subjects vary across scanners
  \citep{navarrogonzalez2026travelling}. 
  In a recent study on mammography FMs, classifiers trained on the features of 
  single datasets failed to generalize to other datasets \citep{germani2025miccai}.
  We extend these findings to brain MRI and show that the magnitude of the
  performance drop is associated with the feature-level separability of the adaptation and
  test cohorts.

  The choice of FM and of the adaptation and test cohorts were the main
  drivers of downstream performance since the random effects explained most of
  the variance captured by the LMM, with the largest being the
  effect of the FM.
  This is expected, as the FM encoders were kept frozen; consequently,
  the extracted features depend on the pretraining data, architecture and
  pretraining scheme of each FM. This is consistent with the finding of
  \citet{dong2025mricore} that the similarity between the pretraining data of an FM and
  the test data strongly influences its segmentation performance. 
  We extend this result by showing a similar effect of the similarity between the 
  adaptation and test cohorts for downstream classification performance under linear probing.
  Furthermore, the feature-space analysis showed that, for most pairs of cohorts, the
  CN participants of two cohorts were further apart in the feature space
  than the AD and CN participants of the same cohort. This indicates that
  the FMs are more sensitive to cohort-related differences than to
  disease-related differences.
  However, it is important to note that across FMs, a stronger encoding of the 
  cohort did not imply worse generalization. For instance, Curia-2 reached the
  highest external AD classification AUC, even though it yielded high cohort
  classification performance, its features clustered by cohort, and its
  cohort differences exceeded its disease differences. Separability
  therefore indicates which target cohorts are at risk for a given FM
  rather than which FM generalizes best. This aligns with the observation of
  \citet{glocker2023split} that the encoding of an attribute in the
  features is a necessary but not a sufficient condition for a classifier to
  use it in making its predictions.

  \subsection{Demographic and acquisition differences}
  
  In the t-SNE embeddings of the FMs, clusters within cohorts aligned
  with scanner manufacturer, consistent with previous findings for
  other medical FMs and imaging models
  \citep{dealmeida2025impact,navarrogonzalez2026travelling}.
  However, differences in scanner manufacturer and field strength
  distributions between cohorts were not significantly associated with
  downstream AD classification performance. Including these variables
  in the LMM also had little effect on the estimated association
  between cohort separability and generalization. 
  In contrast, age differences were significantly associated with
  performance and substantially increased the variance explained by
  the fixed effects. They were largest for pairs involving Nigerian
  Brain, the cohort with the youngest participants. Because age is
  associated with both AD and brain atrophy \citep{leming2023challenges},
  classifiers may exploit age-related features that do not transfer
  to cohorts with a different age distribution. This finding suggests that
  domain shift in brain MRI cohorts is not only a technical imaging problem;
  population composition and biological variation matter at least as much as
  acquisition differences.
  
  Importantly, the association between cohort separability and
  classification performance remained significant after adjustment for
  all covariates, suggesting that separability captures cohort
  differences not accounted for by these summary measures. Scanner
  manufacturer and field strength provide only coarse descriptions of
  image acquisition, and other acquisition factors such as slice thickness or 
  echo time may also contribute to feature-space
  separability. In addition, differences in cohort recruitment and
  diagnostic criteria may introduce further sources of heterogeneity.
  Thus, cohort separability may reflect a combination of
  acquisition-related and population-related differences that extend
  beyond the covariates considered here.
  
  \subsection{Feature harmonization had limited effects on generalization}

  ComBat harmonization with sex as a covariate substantially reduced
  cohort separability, and separability was no longer significantly
  associated with external AD classification AUC. Mean external AUC,
  however, did not change. Reducing cohort separability alone therefore
  did not improve generalization, consistent with findings in
  computational pathology \citep{murchan2024combat} and cross-manufacturer
  brain MRI classification \citep{kushol2023effects}. Two mechanisms may
  explain this. First, ComBat removes additive and multiplicative cohort
  effects from each feature, but cohorts may still differ in how
  disease-related information is represented. Second, diagnosis was not
  among the covariates preserved by ComBat, and AD prevalence
  differed between cohorts, so harmonization may also have removed
  disease-related variation along with the cohort effects.

  Adding age as a covariate alongside sex slightly improved mean external
  AUC, mainly for cohort pairs involving Nigerian Brain, which remained
  highly separable after harmonization. In this cohort, CN participants
  were considerably younger than AD participants. Retaining age-related
  variation may therefore have allowed classifiers to use age as a proxy
  for diagnosis, rather than improving the transfer of disease-related
  information. This suggests that the effect of harmonization depends on
  which biological covariates are retained.

  These findings have an implication for the development of FMs for
  brain MRI analysis: cohort-invariant representations are not necessarily a
  prerequisite for cross-cohort generalization. What matters is that
  representations capture disease-related information that transfers
  across cohorts, even if they also retain cohort-specific information.
  
  \subsection{Implications}

  FM-based classifiers should undergo external validation across
  diverse populations and acquisition settings before clinical
  deployment. In our study, BrainLAT and Nigerian Brain showed the
  largest feature-level differences and the lowest transfer,
  highlighting generalization failures that an evaluation restricted
  to research cohorts would have missed. Performance estimates from
  a single cohort or research cohorts alone may therefore overestimate
  performance in clinical practice. Evaluation should include
  memory-clinic populations, underrepresented populations and varied
  acquisition settings, including low-field MRI, consistent with the
  Universality and Robustness principles of the FUTURE-AI guideline
  \citep{lekadir2025futureai}.

  Cohort separability could help identify settings where additional
  validation is needed. This is consistent with previous applications of
  domain classifiers to detect dataset shift and predict performance
  drops without target labels
  \citep{rabanser2019failing,elsahar2019annotate}. However, our ComBat
  results show that reducing separability alone does not ensure better
  generalization. High separability should therefore prompt validation
  and, where needed, adaptation using representative target-cohort data.
  To support independent evaluation, FM developers should document
  pretraining datasets sufficiently to identify overlap with evaluation
  cohorts and report downstream adaptation datasets or provide
  representative samples. Publicly available adaptation datasets
  further facilitate reproducible assessment of generalization.
  Future development should investigate representations that preserve
  disease-related information across cohorts, through biological
  information incorporated during pretraining
  \citep{navarrogonzalez2026travelling} and bias mitigation during
  adaptation to reduce reliance on cohort-specific features.

  \subsection{Limitations}

  This study has limitations.
  First, we evaluated a single downstream task, binary classification
  of AD versus CN. Future work should assess whether our findings
  extend to other tasks. Second, we evaluated only linear probing of 
  frozen FM encoders,
  which isolates the information in the pretrained representations.
  Other adaptation strategies, including full fine-tuning,
  parameter-efficient fine-tuning \citep{hu2022lora} and in-context
  learning \citep{dong2024icl}, may differ in their sensitivity to
  cohort differences.
  Third, differences in diagnostic criteria and recruitment may
  contribute to the observed variation in performance. In particular,
  OASIS-4 CN participants were recruited through a memory clinic and
  classified as cognitively normal after clinical workup; they may
  therefore differ from CN participants in research cohorts.
  The small Nigerian Brain cohort also limits the precision of
  performance estimates, although our main conclusion held when
  this cohort was excluded. Including these cohorts nevertheless
  captures clinical heterogeneity that would be missed by restricting
  evaluation to research populations.
  Finally, the pretraining data of 3DINO and BrainIAC included scans
  from ADNI and OASIS-3, creating overlap with our evaluation cohorts.
  Although pretraining was self-supervised and did not use diagnostic
  labels, prior exposure to these cohorts may have influenced their
  feature representations, cohort separability and cross-cohort
  transfer.

  \section{Conclusion}\label{sec:conclusion}

  In this study, we investigated the cross-cohort generalization of medical FMs
  for AD classification using six cohorts and six FMs. We found that FMs 
  encode cohort-specific information in their features and that cohort differences
  can outweigh disease-related differences. We showed that for current
  FMs, the downstream performance of linear probing is negatively associated 
  with the feature-level separability between the adaptation and test cohorts, 
  making cohort separability a potential indicator of cross-cohort generalization.
  These findings highlight the need for explicit assessment of domain shift 
  across diverse settings, including clinical cohorts and underrepresented 
  populations, before clinical deployment of FM-based classifiers. 
  Finally, our findings motivate the development
  of cohort-agnostic FMs that encode consistent biological representations 
  across cohorts, thereby improving robustness and real-world generalization.

  \section*{Acknowledgements}

  We thank the participants and investigators of the ADNI, AIBL, OASIS,
  BrainLAT, and Nigerian Brain cohorts, whose data made this study possible.

  ADNI: Data collection and sharing for the Alzheimer's Disease
  Neuroimaging Initiative (ADNI) is funded by the National Institute on
  Aging (National Institutes of Health Grant U19AG024904). The grantee
  organization is the Northern California Institute for Research and
  Education. In the past, ADNI has also received funding from the
  National Institute of Biomedical Imaging and Bioengineering, the
  Canadian Institutes of Health Research, and private sector
  contributions through the Foundation for the National Institutes of
  Health (FNIH) including generous contributions from the following:
  AbbVie, Alzheimer's Association; Alzheimer's Drug Discovery
  Foundation; Araclon Biotech; BioClinica, Inc.; Biogen; Bristol-Myers
  Squibb Company; CereSpir, Inc.; Cogstate; Eisai Inc.; Elan
  Pharmaceuticals, Inc.; Eli Lilly and Company; EuroImmun; F.
  Hoffmann-La Roche Ltd and its affiliated company Genentech, Inc.;
  Fujirebio; GE Healthcare; IXICO Ltd.; Janssen Alzheimer Immunotherapy
  Research \& Development, LLC.; Johnson \& Johnson Pharmaceutical
  Research \& Development LLC.; Lumosity; Lundbeck; Merck \& Co., Inc.;
  Meso Scale Diagnostics, LLC.; NeuroRx Research; Neurotrack
  Technologies; Novartis Pharmaceuticals Corporation; Pfizer Inc.;
  Piramal Imaging; Servier; Takeda Pharmaceutical Company; and
  Transition Therapeutics.

  AIBL: Data used in the preparation of this article were obtained from
  the Australian Imaging Biomarkers and Lifestyle flagship study of
  ageing (AIBL), funded by the Commonwealth Scientific and Industrial
  Research Organisation (CSIRO), which was made available at the ADNI
  database (\url{www.loni.usc.edu/ADNI}). The AIBL researchers
  contributed data but did not participate in analysis or writing of
  this report. AIBL researchers are listed at \url{www.aibl.csiro.au}.

  OASIS: Data were provided in part by OASIS-3: Longitudinal Multimodal
  Neuroimaging: Principal Investigators: T. Benzinger, D. Marcus, J.
  Morris; NIH P30 AG066444, P50 AG00561, P30 NS09857781, P01 AG026276,
  P01 AG003991, R01 AG043434, UL1 TR000448, R01 EB009352. Data were
  provided in part by OASIS-4: Clinical Cohort: Principal
  Investigators: T. Benzinger, L. Koenig, P. LaMontagne.

  BrainLAT: Data were provided in part by the Latin American Brain
  Health Institute (BrainLat), Universidad Adolfo Ib\'a\~nez, Santiago,
  Chile. We thank the BrainLat investigators for making this dataset
  openly available.

  Nigerian Brain cohort: Data were provided in part by the labeled
  Clinical-MRI dataset of Nigerian brains, collected at the RSUTH,
  Intercontinental, and LifeBridge diagnostic centers in Nigeria and
  distributed via brainlife.io. We thank the dataset authors and the
  participating centers.

  \section*{Funding}

  This study was funded by an Erasmus MC Fellowship 2022, TAP-dementia
  -- a ZonMw funded project (\#10510032120003) in the context of the
  Dutch National Dementia Strategy (TAP-Connect sub-grant), and Scan2go
  -- a TKI-LSH funded public-private partnership (LSHM22046-H036).
  E.E.B. and S.K. are supported by EUCAIM, which is co-funded by the
  European Union under Grant Agreement 101100633. This work used the
  Dutch national supercomputer Snellius with the support of the SURF
  Cooperative and a small compute grant from the Dutch Research Council
  (NWO), grant no. EINF-11268. R.B. was supported by an Erasmus+
  Internship Exchange scholarship. The funders had no role in the study
  design, the analysis or interpretation of the data, or the decision
  to submit the manuscript for publication.

  \section*{Data availability}

  All data analyzed in this study are third-party data that are
  publicly available from the original cohort providers; no new data
  were generated by the authors. Access is granted by each provider
  under its own data use agreement. ADNI data are available at
  \url{adni.loni.usc.edu}, AIBL data at \url{aibl.org.au} and through
  the Laboratory of Neuro Imaging Image and Data Archive, OASIS-3 and
  OASIS-4 data at \url{oasis-brains.org}, the BrainLAT dataset through
  \url{https://www.synapse.org/Synapse:syn51549340/wiki/624187}, and
  the Nigerian cohort through a brainlife.io data publication
  (\url{https://doi.org/10.25663/brainlife.pub.61}). The authors did
  not receive special access privileges that other investigators would
  not have. The inclusion criteria and preprocessing steps required to
  reconstruct the analyzed dataset are described in
  Section~\ref{sec:materials} and Appendix~A of the
  Supplementary Material. The code
  used for feature extraction, cohort and disease classification, and
  statistical analysis is available at
  \url{https://gitlab.com/radiology/neuro/cross-cohort-fm-generalizability}.

  \section*{CRediT authorship contribution statement}

  \textbf{Kaouther Mouheb:} Conceptualization, Data curation, Formal
  analysis, Investigation, Methodology, Software, Validation,
  Visualization, Writing -- original draft.
  \textbf{Gennady V. Roshchupkin:} Formal analysis, Methodology,
  Writing -- review \& editing.
  \textbf{Racha Badreddine:} Conceptualization, Methodology,
  Software, Writing -- review \& editing.
  \textbf{Myrthe F. van Haaften:} Conceptualization, Data curation,
  Writing -- review \& editing.
  \textbf{Wenjie Kang:} Conceptualization, Data curation, Writing --
  review \& editing.
  \textbf{Stefan Klein:} Conceptualization, Supervision, Writing --
  review \& editing.
  \textbf{Esther E. Bron:} Conceptualization, Investigation, Funding
  acquisition, Methodology, Project administration, Resources,
  Supervision, Validation, Writing -- review \& editing.

  \section*{Declaration of competing interest}

  The authors declare that they have no known competing financial
  interests or personal relationships that could have appeared to
  influence the work reported in this paper.

  \section*{Declaration of generative AI and AI-assisted technologies
  in the manuscript preparation process}

  During the preparation of this work the authors used Claude
  (Anthropic) as a writing and coding assistant, in order to improve the
  language and structure of the manuscript and to assist with the
  analysis and visualization code. After using this tool, the authors
  reviewed and edited the content as needed and take full responsibility
  for the content of the published article.

  \bibliographystyle{cas-model2-names}
  \bibliography{references}

  \clearpage
  \onecolumn
  \renewcommand{\theHtable}{\thetable}
  \renewcommand{\theHfigure}{\thefigure}
  \begin{center}
    {\LARGE\bfseries Supplementary Material\par}
  \end{center}
  \vspace{6pt}

  \appendix
  \setcounter{table}{0}
  \setcounter{figure}{0}
  \renewcommand{\thetable}{A.\arabic{table}}
  \renewcommand{\thefigure}{A.\arabic{figure}}

  \section{Additional data information}\label{app:data}

  \subsection{Diagnostic label harmonization across cohorts}
  \label{app:data_diagnostic}
  The six cohorts assign diagnostic labels independently, using
  criteria and data collection instruments that were not designed to be
  interoperable. We therefore mapped each cohort's native diagnostic
  variable onto a common binary outcome (AD vs.\ CN) rather than
  adopting a single external standard, since no common data element set
  covers dementia diagnostic labels across these cohorts.
  Table~\ref{tab:labels} reports, for each cohort, the source metadata
  file, the exact variable values assigned to each class, and the
  diagnostic criteria under which those values were originally determined.

  \begin{table*}[width=\textwidth,cols=4,pos=h]
    \caption{Operational definition of the outcome variable (AD
      vs.\ CN) in each cohort: the source metadata file, the variable
      values mapped to each class, and the diagnostic criteria under
      which those values were originally assigned. Diagnostic criteria
      were not harmonized prospectively across cohorts; labels were
      mapped to a common binary AD/CN outcome as specified
    below.}\label{tab:labels}
    \begin{tabular*}{\tblwidth}{@{}P{58pt}P{110pt}P{150pt}P{140pt}@{}}
      \toprule
      Cohort & Source file & Variable $\rightarrow$ label & Underlying
      diagnostic criteria \\
      \midrule
      ADNI & ADNIMERGE (25 May 2025) & \path{DX_bl} = AD $\rightarrow$
      AD; \path{DX_bl} = CN $\rightarrow$ CN & NINCDS-ADRDA criteria. \\
      AIBL & \path{aibl_pdxconv_01-Jun-2018.csv} & \texttt{DXCURREN} =
      3 $\rightarrow$ AD; \texttt{DXCURREN} = 1 $\rightarrow$ CN &
      NINCDS-ADRDA criteria. \\
      OASIS-3 & \path{OASIS3_UDSd1_diagnoses.csv} & \texttt{NORMCOG} =
      1 $\rightarrow$ CN; (\texttt{alzdis} = 1 \& \texttt{alzdisif} =
      1) or (\texttt{PROBAD} = 1 \& \texttt{PROBADIF} = 1)
      $\rightarrow$ AD & NACC Uniform Data Set clinician/consensus
      diagnosis; AD restricted to primary etiology. \\
      OASIS-4 & \path{OASIS4_data_clinical.csv} & \path{final_dx} $\in$
      \{Alzheimer Disease Dementia, Early Onset AD, AD Variant\}
      $\rightarrow$ AD; \path{final_dx} = Cognitively Normal
      $\rightarrow$ CN & Consensus final diagnosis following full
      clinical workup; memory-clinic referral cohort, so CN
      participants presented with cognitive concerns. \\
      BrainLAT & \path{BrainLat_Demographic_MRI.csv} &
      \texttt{diagnosis} = AD $\rightarrow$ AD; \texttt{diagnosis} = CN
      $\rightarrow$ CN & Site-level clinical criteria across multiple
      Latin American centers. \\
      Nigerian Brain & Participant metadata
      (\url{https://doi.org/10.25663/brainlife.pub.61}) & Clinical
      Group = Dementia $\rightarrow$ AD; Clinical Group = Control
      $\rightarrow$ CN & Routine clinical diagnosis of age-related
      dementia at three Nigerian diagnostic centers, without
      standardized research criteria or biomarker confirmation. \\
      \bottomrule
    \end{tabular*}
  \end{table*}

  \subsection{Inclusion and exclusion}
  \label{app:data_inc_ex}
\begin{figure*}[t]
    \centering
    \includegraphics[width=0.85\textwidth]{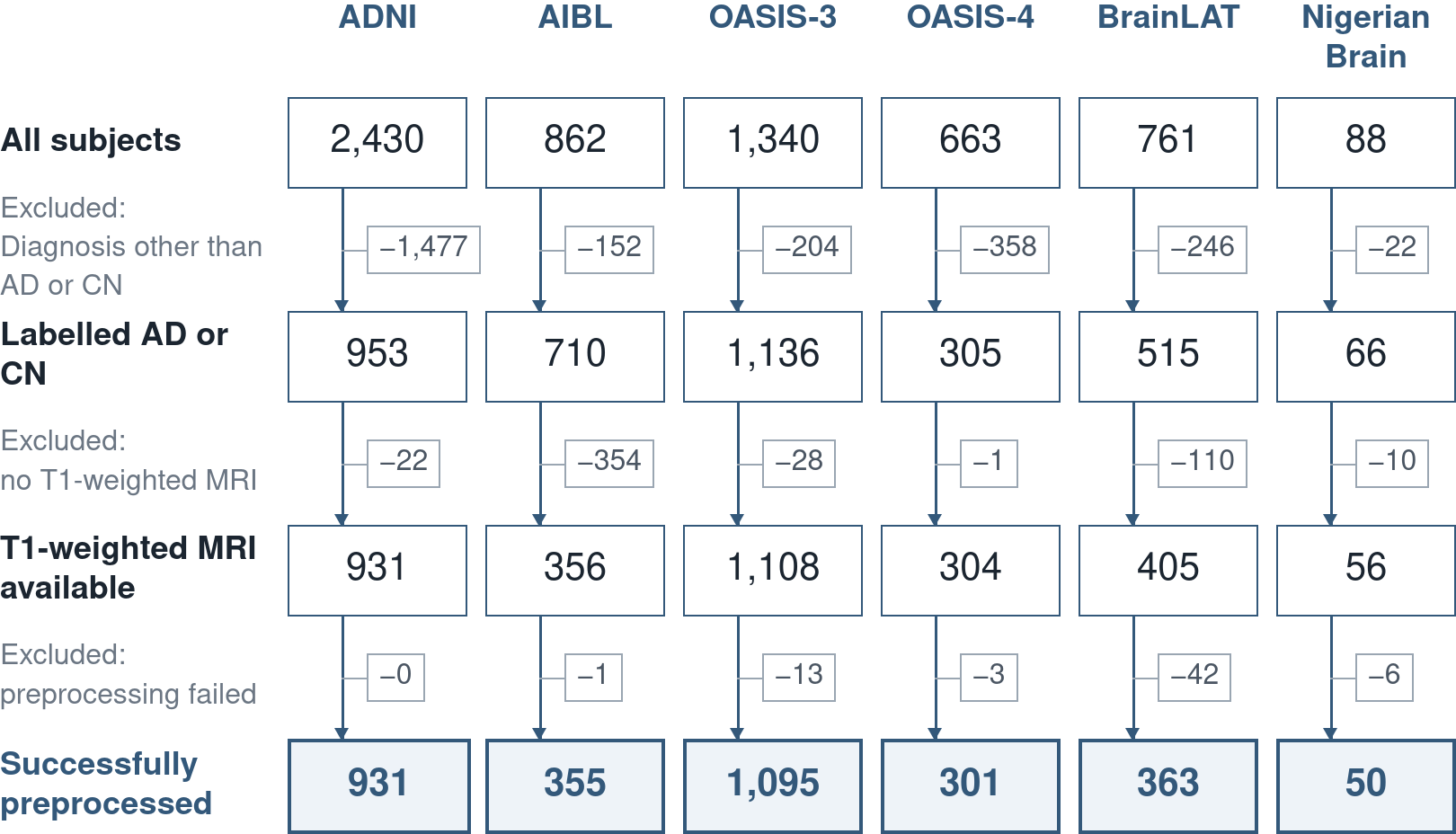}
    \caption{Data inclusion and exclusion flowchart per
    cohort.}\label{fig:flowchart}
  \end{figure*}

  The sample inclusion and exclusion flow for each cohort is presented
  in Figure~\ref{fig:flowchart}. After automatic preprocessing, each scan
  was checked manually by plotting the middle axial, sagittal, and
  coronal slices to identify and exclude cases with major preprocessing
  failures. For the BrainLAT cohort, multiple participants ($n=18$)
  from the ``COB'' center had a major artifact in the original raw scan
  and were therefore excluded.

  \subsection{Image acquisition parameters}
  \label{app:data_imaging}
  Table~\ref{tab:acquisition} summarizes the scanner manufacturers,
  magnetic field strengths and slice spacing of the scans of each
  cohort.

  \begin{table}[width=\textwidth,cols=4,pos=h!]
    \caption{Summary of key image acquisition parameters per cohort.
      The last column shows the histogram of the slice spacing (mm) of
    the scans.}\label{tab:acquisition}
    \begin{tabular*}{\tblwidth}{@{}LLLL@{}}
      \toprule
      Cohort & Manufacturer (\%) & Magnetic field strength (\%) & Slice
      spacing (mm) \\
      \midrule
      ADNI & \makecell[l]{Siemens: 49.5\\ GE: 35.0\\ Philips: 15.5} &
      \makecell[l]{1.5\,T: 43.9\\ 3.0\,T: 56.1} &
      \raisebox{-.5\height}{\includegraphics[height=2cm]{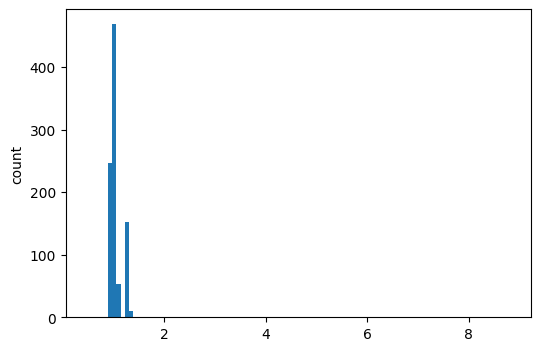}}
      \\
      OASIS-3 & Siemens: 100.0 & \makecell[l]{1.5\,T: 5.5\\ 3.0\,T:
      94.5} &
      \raisebox{-.5\height}{\includegraphics[height=2cm]{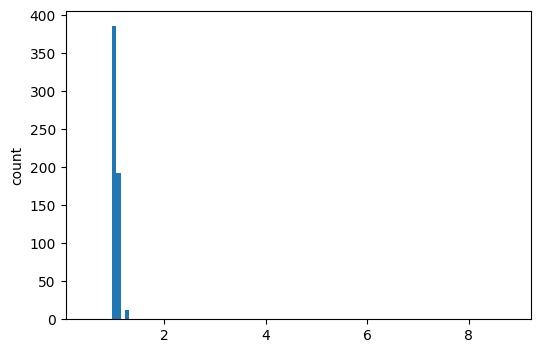}}
      \\
      OASIS-4 & Siemens: 100.0 & \makecell[l]{1.5\,T: 6.6\\ 3.0\,T:
      93.4} &
      \raisebox{-.5\height}{\includegraphics[height=2cm]{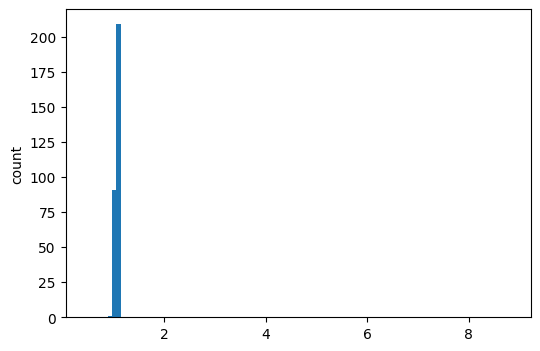}}
      \\
      AIBL & Siemens: 100.0 & \makecell[l]{1.5\,T: 23.4\\ 3.0\,T: 76.6}
      &
      \raisebox{-.5\height}{\includegraphics[height=2cm]{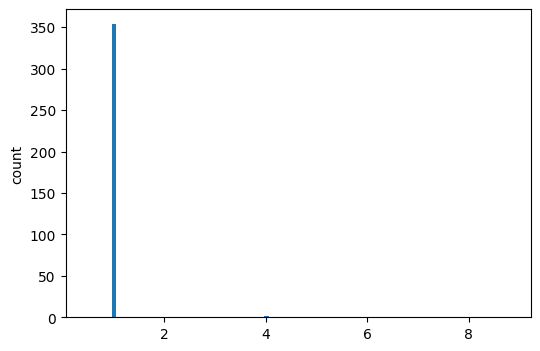}}
      \\
      BrainLAT & \makecell[l]{Siemens: 53.4\\ GE: 2.2\\ Philips:
      35.0\\ Unknown: 9.4} & \makecell[l]{1.5\,T: 61.2\\ 3.0\,T: 38.8}
      &
      \raisebox{-.5\height}{\includegraphics[height=2cm]{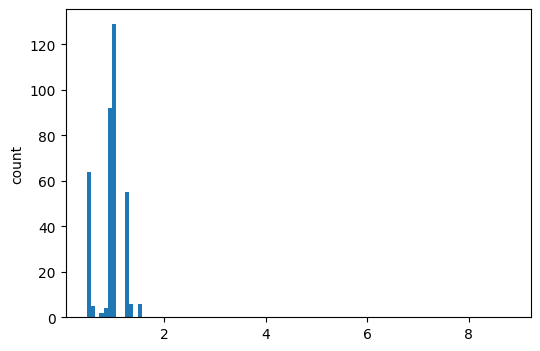}}
      \\
      Nigerian Brain & \makecell[l]{GE: 36.0\\ Hitachi: 54.0\\ Toshiba:
      10.0} & \makecell[l]{0.3\,T: 54.0\\ 1.5\,T: 46.0} &
      \raisebox{-.5\height}{\includegraphics[height=2cm]{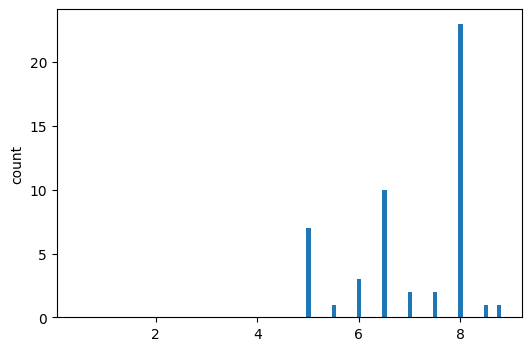}}
      \\
      \bottomrule
    \end{tabular*}
  \end{table}

  \setcounter{table}{0}
  \setcounter{figure}{0}
  \renewcommand{\thetable}{B.\arabic{table}}
  \renewcommand{\thefigure}{B.\arabic{figure}}

  \clearpage
  \section{Foundation models}\label{app:fms}

  \subsection{Foundation models used in this study}

  Table~\ref{tab:fms} summarizes the six FMs and the feature extraction
  used in this study (Section~4.1).

  \begin{table}[width=\textwidth,cols=7,pos=h!]
    \caption{Foundation models and feature extraction. The tokens of a
      scan are pooled into a scan-level feature vector of dimension Dim.,
      with mean pooling in the main analysis and with max or GeM pooling
      in the pooling ablation (Section~4.6). ViT: vision
    transformer.}\label{tab:fms}
    \begin{tabular*}{\tblwidth}{@{}P{58pt}P{70pt}P{66pt}P{98pt}P{64pt}P{68pt}P{22pt}@{}}
      \toprule
      FM & Encoder & Pretraining objective & Pretraining data & Encoder
      input & Tokens per scan & Dim. \\
      \midrule
      SAM-Med3D & 3D ViT (SAM-Med3D-turbo) & Promptable segmentation &
      SA-Med3D-140K: 22k 3D images, 143k masks, multiple modalities &
      3D, $128^3$ & $8^3=512$ positions & 384 \\
      BrainIAC & 3D ViT-B, $16^3$ patches & Contrastive (SimCLR) &
      Brain MRI, multiple sequences & 3D, $96^3$ & $6^3=216$ patch
      tokens & 768 \\
      3DINO & 3D ViT & Self-distillation (DINOv2 in 3D) & $\sim$100k
      multimodal 3D scans, $>$10 organs & 3D, $96^3$ & none (class
      token) & 1024 \\
      Medical-SAM2 & SAM~2 image encoder & Promptable segmentation &
      SAM~2 adapted to medical images and volumes & 2D, 189 axial
      slices, $512^2$ & $189\times32^2$ positions & 256 \\
      Curia-2 & ViT-B/16, 86M parameters & Self-distillation (DINOv2
      adapted to radiology) & Routine CT and MRI of one hospital: 164M
      CT and 64M MR images (2D slices) & 2D, axial
      slices with brain, $512^2$ & one class token per slice & 768 \\
      nnFoundation (ViT) & Primus ViT, $8^3$ patches, 674M parameters &
      Masked autoencoding & 2.1M CT, MRI and PET volumes from 125
      datasets & 3D, $192^3$, no resampling & $24^3=13{,}824$ patch
      tokens & 1056 \\
      \bottomrule
    \end{tabular*}
  \end{table}

  \subsection{Preprocessing}\label{app:fms_prep}

  For the 3D encoders of SAM-Med3D, BrainIAC and 3DINO, the volume was resized along its
  longest axis with trilinear interpolation (preserving the aspect
  ratio), zero-padded to a cube of $128^3$ (SAM-Med3D) or $96^3$ voxels
  (BrainIAC and 3DINO), and z-scored over its nonzero (brain) voxels.
  For nnFoundation (ViT), following its pretraining plan, the volume
  was cropped to the bounding box of the brain, z-scored, and
  center-padded or cropped to $192^3$ voxels without resampling. For
  Medical-SAM2, every axial slice of the volume was min--max scaled to
  $[0, 255]$, replicated to three
  channels, resized to $512\times512$ pixels and normalized with the
  ImageNet mean and standard deviation. For Curia-2, the volume was
  reoriented to the slice orientation used in its pretraining, and the
  axial slices containing brain were zero-padded to a square, resized
  to $512\times512$ pixels with bicubic interpolation, and z-scored
  jointly over all slices of the scan.

  \setcounter{table}{0}
  \setcounter{figure}{0}
  \renewcommand{\thetable}{C.\arabic{table}}
  \renewcommand{\thefigure}{C.\arabic{figure}}

  \clearpage
  \section{Internal and external AD classification
  performance}\label{app:intext}

  \begin{figure*}[h]
    \centering
    \includegraphics[width=\textwidth]{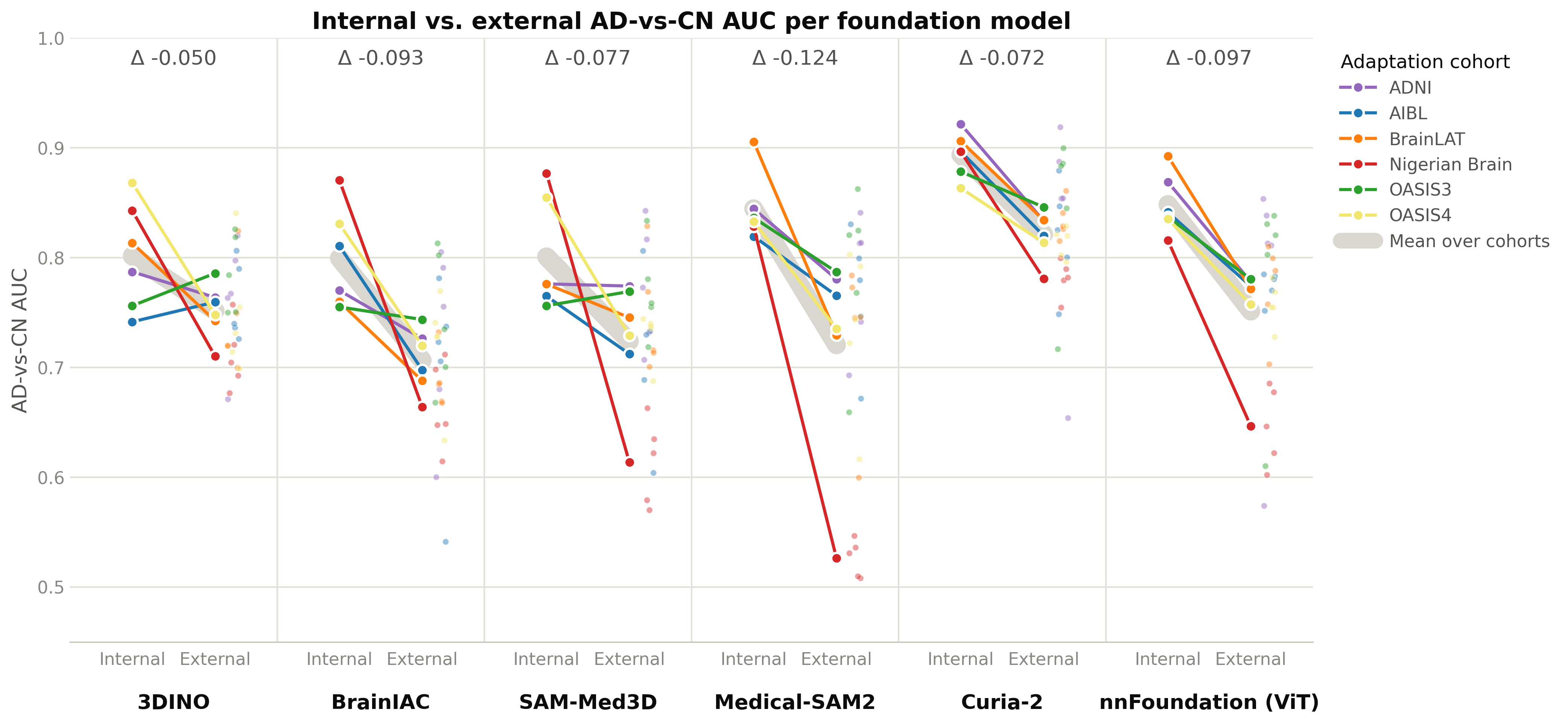}
    \caption{Internal (held-out 30\% of the adaptation cohort) versus
      external (unseen cohorts) AD-vs-CN AUC per FM, averaged over 20
      iterations. Lines connect the internal AUC of each adaptation cohort
      to its mean external AUC; small points show the individual test
      cohorts; the grey line shows the mean over adaptation cohorts and
      $\Delta$ the mean drop. The internal AUC is slightly optimistic
      because the same fold is used to select the learning rate
    (Section~4.3.2).}\label{fig:intext}
  \end{figure*}

  \setcounter{table}{0}
  \setcounter{figure}{0}
  \renewcommand{\thetable}{D.\arabic{table}}
  \renewcommand{\thefigure}{D.\arabic{figure}}
  \setcounter{algorithm}{0}
  \renewcommand{\thealgorithm}{D.\arabic{algorithm}}

  \clearpage
  \section{Cohort-relabeling permutation test}\label{app:mantel}

  The LMM of Eq.~(2) treats the observations as conditionally
  independent given the random effects, whereas observations that share
  cohorts are related in more complex ways; for instance, each separability
  value is used for both directions of a cohort pair. As a complementary
  analysis that does not rely on these assumptions, we performed a
  Mantel-type permutation test \citep{mantel1967} that permutes whole cohorts
  rather than individual observations. The test asks whether, for a
  probe adapted
  on a given cohort, the test cohorts that are more separable from the
  adaptation cohort are also those to which the AD probe transfers worse.

  For each FM $m$, the iteration-averaged separabilities of
  Eq.~(1) form a symmetric $6\times6$ matrix $\mathbf{X}_m$, with
  $\mathbf{X}_m[s,t]=\mAcoh_{m,st}$, and the iteration-averaged external AUCs
  a $6\times6$ matrix $\mathbf{Y}_m$, with $\mathbf{Y}_m[s,t]=\mAdis_{m,st}$;
  rows index the adaptation cohort and columns the test cohort, and the
  diagonals are excluded. For each FM and adaptation cohort $s$, we computed
  the Spearman correlation $\rho_{m,s}$ between row $s$ of $\mathbf{X}_m$ and
  row $s$ of $\mathbf{Y}_m$, i.e., across the five test cohorts, and used the
  mean $\bar{\rho}$ of the $6\times6=36$ correlations (six FMs and six
  adaptation cohorts) as the test statistic. A negative $\bar{\rho}$ means
  that, for a given adaptation cohort, the AD probe transfers worse to the
  test cohorts that are more separable from it.

  Under the null hypothesis of no association, the cohort labels of the
  separability matrices are exchangeable. We therefore applied each of the
  $6!=720$ permutations of the six cohort labels to the rows and columns of
  every $\mathbf{X}_m$ (the same permutation for all FMs), keeping
  $\mathbf{Y}_m$ fixed, and recomputed $\bar{\rho}$
  (Algorithm~\ref{alg:mantel}). Permuting whole cohorts preserves the
  dependence between the entries of the matrices that share a cohort, which
  a permutation of individual entries would break. Because all permutations
  are enumerated, including the identity, the permutation distribution of
  $\bar{\rho}$ is exact and the smallest attainable $p$-value is $1/720$.
  As the hypothesis is directional, we report the
  one-sided $p$-value for a negative association.

  \begin{algorithm*}[h]
    \caption{Cohort-relabeling permutation test of the association between
    cohort separability and external AD classification AUC.}\label{alg:mantel}
    \begin{algorithmic}[1]
      \Require For each FM $m\in\mathcal{F}$, the matrices
      $\mathbf{X}_m[s,t]=\mAcoh_{m,st}$ and $\mathbf{Y}_m[s,t]=\mAdis_{m,st}$,
      $s\ne t\in\{1,\dots,6\}$ (Eq.~1)
      \Ensure Test statistic $\bar{\rho}_{\mathrm{obs}}$ and exact
      one-sided $p$-value
      \Function{Statistic}{$\{\mathbf{X}_m\}_{m\in\mathcal{F}}$,
      $\{\mathbf{Y}_m\}_{m\in\mathcal{F}}$}
      \For{\textbf{each} $m\in\mathcal{F}$ and $s=1$ \textbf{to} $6$}
      \State $\rho_{m,s}\gets$ Spearman correlation between
      $(\mathbf{X}_m[s,t])_{t\ne s}$ and $(\mathbf{Y}_m[s,t])_{t\ne s}$
      \Comment{five test cohorts}
      \EndFor
      \State \Return
      $\bar{\rho}=\frac{1}{6\,|\mathcal{F}|}\sum_{m}\sum_{s}\rho_{m,s}$
      \EndFunction
      \State $\bar{\rho}_{\mathrm{obs}}\gets$
      \Call{Statistic}{$\{\mathbf{X}_m\}$, $\{\mathbf{Y}_m\}$}
      \For{\textbf{each} permutation $\pi$ of $\{1,\dots,6\}$}
      \Comment{$6!=720$ permutations, including the identity}
      \State $\mathbf{X}^{\pi}_m[s,t]\gets\mathbf{X}_m[\pi(s),\pi(t)]$ for all
      $m\in\mathcal{F}$ and $s\ne t$
      \Comment{same $\pi$ for every FM; $\mathbf{Y}_m$ unchanged}
      \State $\bar{\rho}_{\pi}\gets$
      \Call{Statistic}{$\{\mathbf{X}^{\pi}_m\}$, $\{\mathbf{Y}_m\}$}
      \EndFor
      \State $p_{\text{one-sided}}\gets\frac{1}{720}\,\big|\{\pi:
      \bar{\rho}_{\pi}\le\bar{\rho}_{\mathrm{obs}}\}\big|$
      \State \Return $\bar{\rho}_{\mathrm{obs}}$, $p_{\text{one-sided}}$
    \end{algorithmic}
  \end{algorithm*}

\begin{figure}[t]
    \centering
    \includegraphics[width=0.7\linewidth]{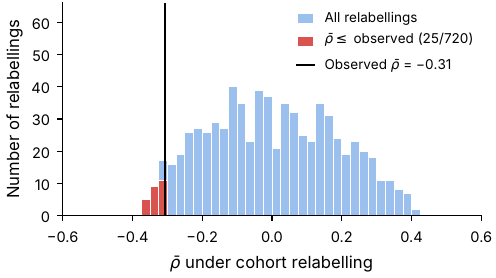}
    \caption{Permutation distribution of the test statistic $\bar{\rho}$
      over the 720 relabelings of the six cohorts. The vertical line marks
      the observed value ($\bar{\rho}=-0.31$); the relabelings with
      $\bar{\rho}$ lower than or equal to the observed value (red, 25 of
      720) give the exact one-sided $p$-value
    ($p=0.035$).}\label{fig:mantel}
  \end{figure}

  The observed statistic was $\bar{\rho}=-0.31$. Of the 720 cohort
  relabelings, including the identity, 25 gave a $\bar{\rho}$ lower than
  or equal to the observed value (Figure~\ref{fig:mantel}), which corresponds
  to an exact one-sided $p=25/720=0.035$.

  \clearpage
  \setcounter{table}{0}
  \setcounter{figure}{0}
  \renewcommand{\thetable}{E.\arabic{table}}
  \renewcommand{\thefigure}{E.\arabic{figure}}

  \section{Additional feature-space analyses}\label{app:featurespace}

\begin{figure}[!htbp]
    \centering
    \includegraphics{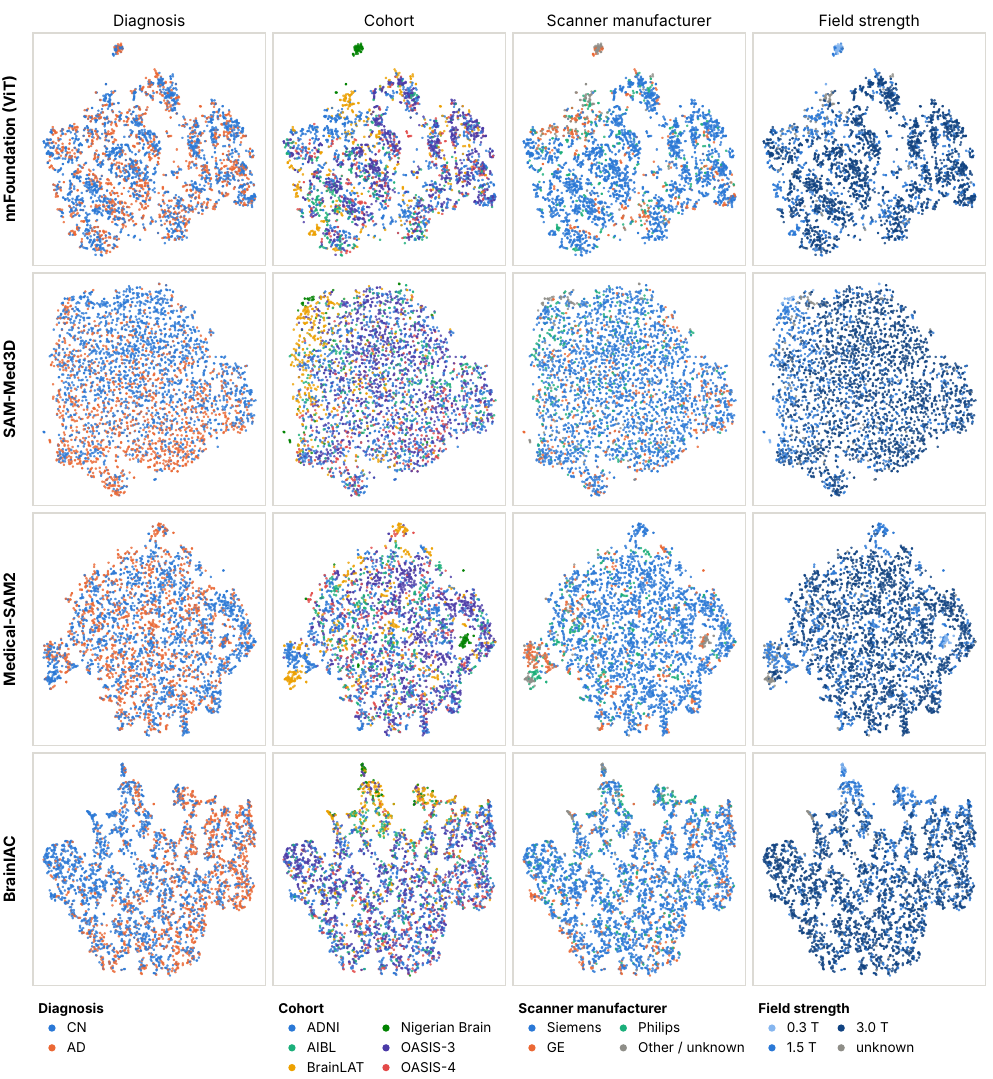}
    \caption{t-SNE embeddings of the features of all 3095 scans for the
      four FMs not shown in Figure~5, colored by diagnosis,
      cohort, scanner manufacturer and magnetic field
    strength.}\label{fig:tsne_supp}
  \end{figure}

\begin{figure}[!htbp]
    \centering
    \includegraphics{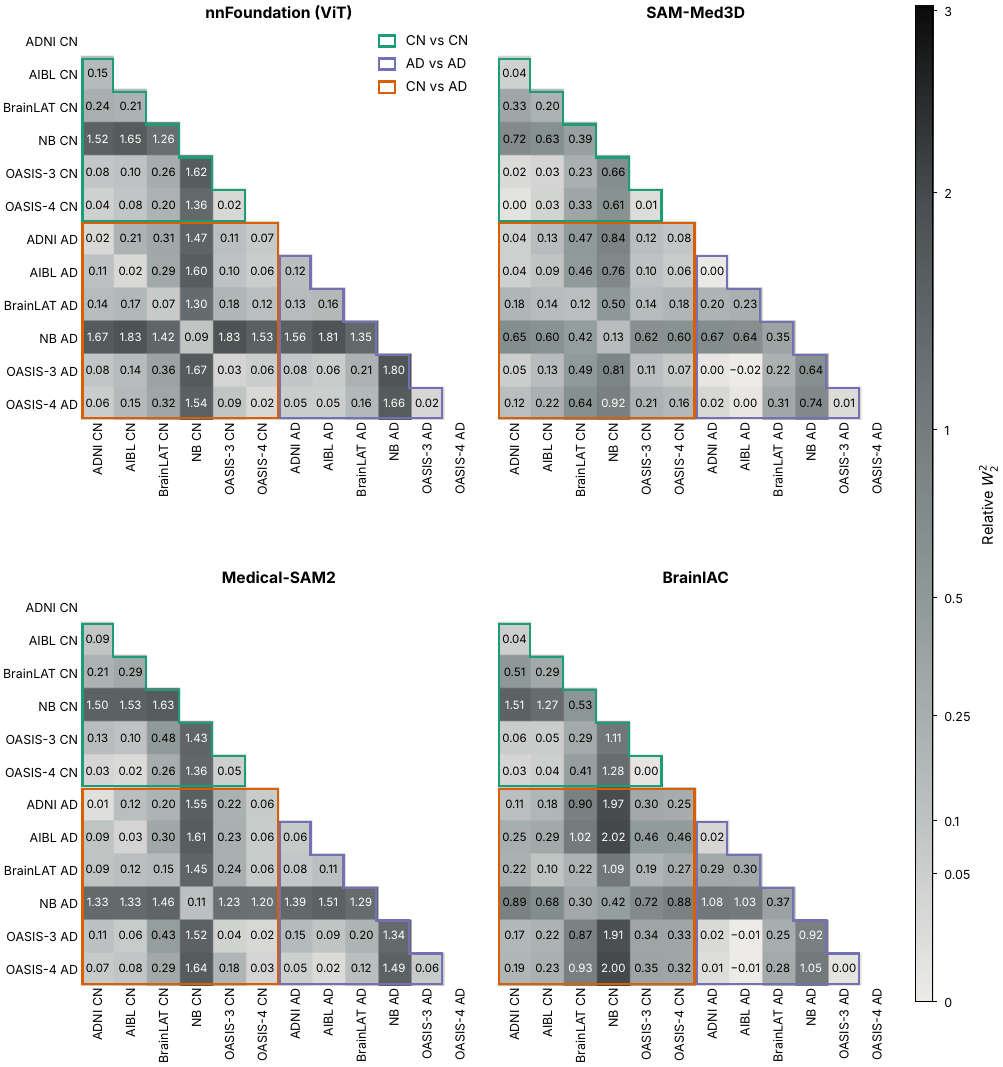}
    \caption{Relative 2-Wasserstein distances between the groups of scans
      of each cohort and diagnosis for the four FMs not shown in
      Figure~6, on the same color scale. NB: Nigerian
    Brain.}\label{fig:w2_supp}
  \end{figure}

\begin{figure}[!htbp]
    \centering
    \includegraphics{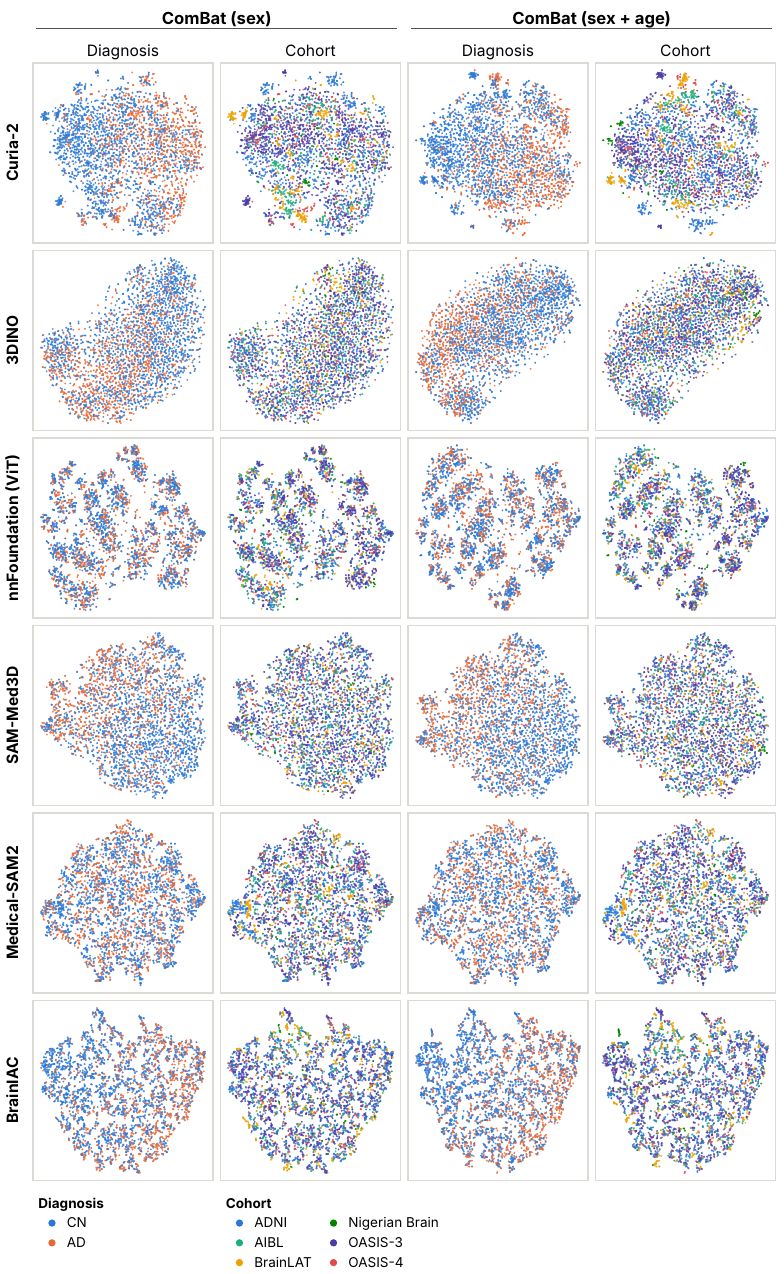}
    \caption{t-SNE embeddings of the features harmonized with ComBat using
      sex, or sex and age, as covariates, colored by diagnosis and
    cohort.}\label{fig:tsne_combat}
  \end{figure}

\begin{figure}[!htbp]
    \centering
    \includegraphics{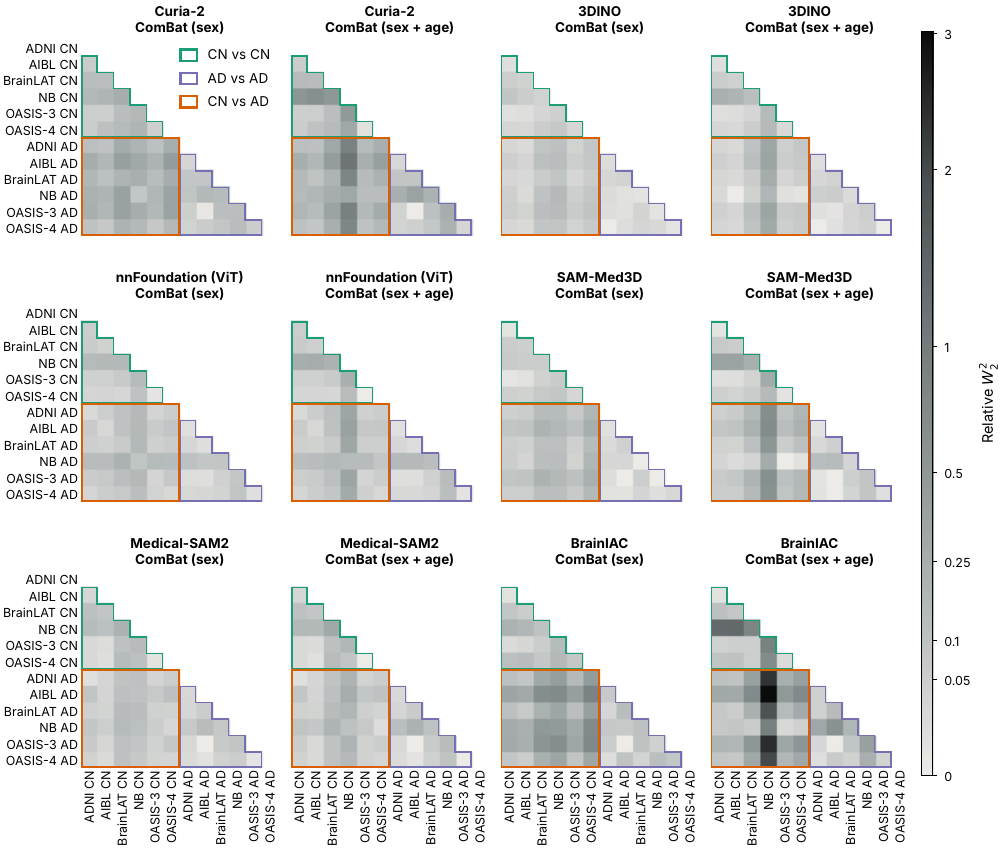}
    \caption{Relative 2-Wasserstein distances between the groups of scans
      of each cohort and diagnosis for the features harmonized with ComBat
      using sex, or sex and age, as covariates, on the same color scale as
      Figs.~6 and~\ref{fig:w2_supp}. NB: Nigerian
    Brain.}\label{fig:w2_combat}
  \end{figure}

  Figs.~\ref{fig:tsne_supp} and~\ref{fig:w2_supp} show the t-SNE
  embeddings and the relative 2-Wasserstein distances of the four FMs not
  shown in Figs.~5 and~6.
  Figs.~\ref{fig:tsne_combat} and~\ref{fig:w2_combat} show them for all
  six FMs after harmonization with ComBat (Section~4.5).

\end{document}